\documentclass[10pt,twocolumn,letterpaper]{article}

\usepackage{xspace}
\usepackage{lipsum}
\usepackage{placeins}
\usepackage{fontawesome5}

\usepackage{cvpr}              

\usepackage{cuted}
\usepackage{caption}

\definecolor{cvprblue}{rgb}{0.21,0.49,0.74}
\definecolor{projectblue}{HTML}{003B80}
\usepackage[
  breaklinks,
  colorlinks,
  allcolors=cvprblue
]{hyperref}
\usepackage{booktabs}
\usepackage{multirow}
\usepackage[table]{xcolor}
\def\confName{CVPR}
\def\confYear{2027}

\newcommand{\ours}{Planopolis\xspace}
\newcommand{\ourscond}{Cascaded Semantic Conditioning\xspace}
\newcommand{\slat}{SL\textsc{at}\xspace}
\newcommand{\paragrapht}[1]{\noindent\textbf{#1}}

\title{
Planopolis: From a Single Layout to a Realistic 3D Urban World
}

\author{
Sangoh Kim$^{1}$ \quad
Jinhyeok Choi$^{1}$ \quad
Soojong Jeon$^{1}$ \quad
Youngjin Shin$^{1}$ \quad
Yoonchan Kim$^{2}$ \\
Namwoo Kim$^{1,3}$ \quad
Donghyun Yoon$^{1,3}$ \quad
Yoonjin Yoon$^{1,3\dagger}$ \quad
Seungryong Kim$^{1\dagger}$ \\[0.5em]
$^{1}$KAIST AI \qquad $^{2}$Yonsei University \qquad $^{3}$KAIST Urban Institute \\[0.5em]
{\large
\href{https://cvlab-kaist.github.io/Planopolis}
{\textcolor{projectblue}{\faGlobe\ Project Page}}
\qquad
\href{https://github.com/cvlab-kaist/Planopolis}
{\textcolor{projectblue}{\faGithub\ Code}}
}
}

\begin{document}

\maketitle

\begingroup
\renewcommand{\thefootnote}{\fnsymbol{footnote}}
\footnotetext[2]{Co-corresponding authors.}
\endgroup

\begin{strip}
  \vspace{-50pt}
  \centering
  \includegraphics[width=\linewidth]{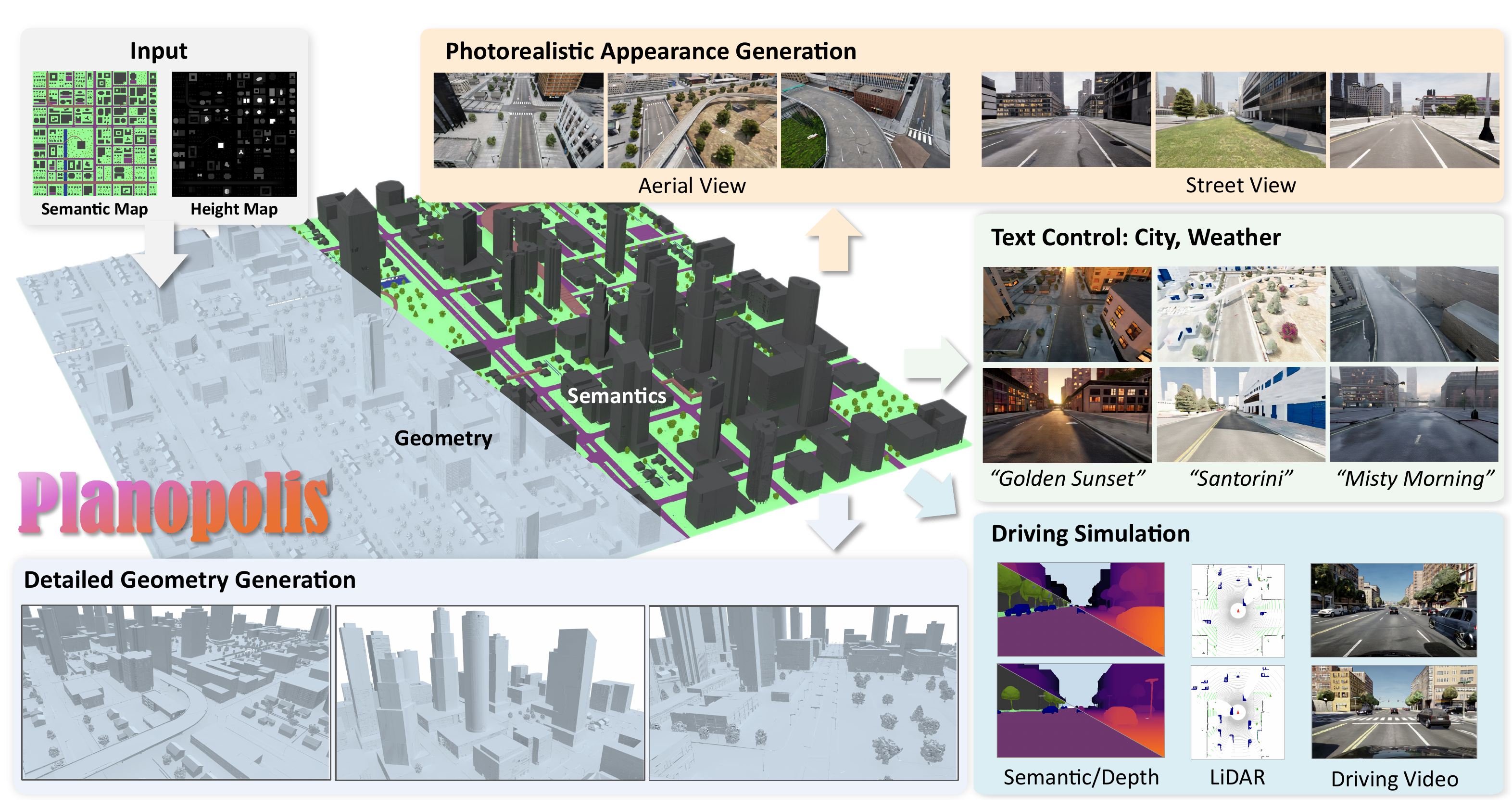}
  \vspace{-15pt}
  \captionsetup{hypcap=false}
  \captionof{figure}{
    \textbf{\ours{}} generates semantic urban meshes from given layouts.
    These semantics remain attached to the generated
    geometry, enabling geometry-consistent semantic
    guidance for photorealistic urban scene generation.
  }
  \label{fig:teaser}
  \captionsetup{hypcap=true}
\end{strip}

\begin{abstract}
Generating realistic 3D urban scenes from top-down layouts 
remains challenging, as existing approaches struggle to produce 
detailed geometry while faithfully preserving the input layout.
Moreover, realistic appearance generation benefits from semantic 
guidance that is not readily available for newly generated geometry.
We introduce \textbf{\ours{}}, a framework that generates detailed 
semantic urban meshes directly from semantic 
and height maps.
Building upon a pretrained 3D generative model, we propose 
{\ourscond{}}, which progressively integrates semantic 
conditioning and decoding across generation stages.
Height-aware semantic distribution lifting guides sparse structure 
generation, while predicted voxel semantics guide shape generation 
and subsequent face semantic decoding.
The resulting semantic meshes provide spatially aligned depth 
and semantic conditions for video diffusion, enabling realistic 
appearance generation along camera trajectories with flexible 
text-driven control.
Extensive experiments across diverse urban layouts demonstrate 
that \ours{} achieves state-of-the-art layout adherence and 
structural coherence while producing realistic and semantically 
faithful urban appearances.
\end{abstract}
\section{Introduction}
\label{sec:intro}

Generating realistic 3D urban scenes is important for applications such as autonomous driving simulation, urban planning, and digital twins. Recent studies~\cite{genrecon,worldrecon,extend3d,sat3dgen,worldgrow,trellisworld,earthcrafter,majutsucity,map2world,sat2city} have explored generating 3D scenes from various inputs, including single- or multi-view images, text descriptions, and structured layouts. While image-based inputs provide rich visual cues, top-down layouts offer direct control over the spatial organization of urban scenes without requiring reference imagery. In particular, top-down semantic and height maps provide intuitive specifications of building footprints, road networks, and elevation constraints~\cite{majutsucity,map2world,sat2city,hua2026sat2cityv2,citydreamer,gaussiancity}. In this work, we aim to generate realistic 3D urban scenes from such layouts, preserving the prescribed spatial structure while synthesizing detailed geometry and appearance.

Recent advances in 3D generative models~\cite{trellis2,trellis,lai2025hunyuan3d,triposg} have substantially improved the quality of generated meshes, motivating their extension from individual objects to larger-scale scenes~\cite{majutsucity,map2world,hua2026sat2cityv2,trellisworld,genrecon}. However, generating structurally coherent 3D urban scenes that faithfully follow input layouts remains challenging. Existing layout-conditioned approaches construct scenes using predefined assets or simple geometric primitives~\cite{citycraft, urbanworld,citygenagent}, compose independently generated objects~\cite{majutsucity}, or jointly synthesize geometry at the region or block level~\cite{map2world,yocity}. Methods relying on predefined assets or geometric primitives offer predictable spatial placement but limit geometric complexity and diversity. Object-level composition generates individual assets before assembling them into a scene, which can introduce discrepancies between the generated geometry and the prescribed layouts. Meanwhile, region- or block-level generation captures larger spatial contexts but often provides limited control over fine-grained layout constraints, potentially producing fragmented or incomplete geometry that deviates from the input layout.

Realistic appearance generation presents an additional challenge due to the scarcity of high-quality textured 3D city assets. Pretrained diffusion models~\cite{holdm,cosmostransfer,wan2025,jiang2025vace, wu2025hunyuanvideo, cosmostransfer25} capture rich visual priors from large-scale real-world imagery, offering a promising alternative for photorealistic appearance generation. Existing approaches have explored conditioning diffusion models on untextured 3D assets~\cite{urbanworld}, yet geometric guidance alone provides limited control over the semantic appearance. 
To incorporate semantic guidance, other methods rely on pre-existing semantic urban meshes~\cite{mess,citypaint,scenegenesis}.
However, generating such semantic meshes directly from user-defined layouts remains challenging.

To address these challenges, we introduce \textbf{\ours{}}, 
a framework that generates detailed urban meshes with per-face 
semantics directly from top-down layouts.
Building upon a pretrained 3D generative model~\cite{trellis2}, 
we propose {\ourscond{}}, which progressively integrates 
semantic conditioning and decoding throughout the multi-stage 
3D generation process.
To bridge the gap between 2D layouts and 3D representations, 
we first employ height-aware lifting to construct spatially 
aligned voxel-wise semantic distributions that guide sparse 
structure generation.
A voxel semantic decoder then predicts fine-grained voxel 
semantics from the generated sparse structure latent, which 
in turn guide shape \slat{} generation.
Finally, a face semantic decoder leverages both the generated 
shape \slat{} and the predicted voxel semantics to assign 
semantic labels to mesh faces.
By coupling geometry generation with progressive semantic 
conditioning and decoding, our framework produces detailed 
urban meshes with surface-aligned semantics that faithfully 
reflect the input layout.

Finally, we render depth and semantic sequences from the generated mesh along specified camera trajectories to condition a video diffusion model~\cite{cosmostransfer25}. Together with text prompts, these spatially aligned conditions enable photorealistic urban appearance generation with flexible control over architectural styles, weather, and lighting, while preserving the underlying city geometry and semantics.

Extensive experiments demonstrate that \ours{} achieves state-of-the-art layout adherence and structural coherence across diverse urban layouts, enabling realistic and semantically faithful urban appearance generation.

To summarize, our contributions are as follows:
\begin{itemize}
  \item We introduce \textbf{\ours{}}, the first framework that 
  generates detailed semantic urban meshes directly from top-down 
  layouts, enabling realistic urban scene generation without relying 
  on pre-existing semantic meshes.

  \item We propose {\ourscond{}}, which progressively 
  integrates semantic conditioning and decoding across 3D generation 
  stages. Starting from layout-derived semantic conditions, 
  our approach progressively predicts voxel and face semantics 
  to guide geometry generation and downstream appearance synthesis.

  \item Through extensive experiments across diverse urban layouts, 
  we demonstrate superior layout adherence and structural coherence 
  over existing methods, as well as the effectiveness of our 
  generated semantic meshes in guiding realistic and semantically 
  faithful appearance generation.
\end{itemize}
\section{Related Work}
\label{sec:relwork}

\paragrapht{3D generative models and scene-scale extension.}
Recent 3D generative models have demonstrated high-quality mesh generation with rich geometric details~\cite{clay, triposg, lai2025hunyuan3d, trellis, trellis2}. Extending these object-level priors to larger environments has been explored through scene-level generative training~\cite{blockfusion, lt3sd, scenefactor}, training-free adaptation of pretrained generators~\cite{trellisworld, extend3d}, and chunk-based generative reconstruction~\cite{genrecon}. While these approaches enable generation beyond individual objects, faithfully incorporating spatially aligned urban layouts remains challenging.

\paragrapht{Layout-conditioned urban scene generation.}
Existing approaches differ in how they translate spatial layouts 
into 3D geometry.
\textit{Neural rendering methods}~\cite{infinicity,citydreamer,gaussiancity} 
synthesize urban scenes using neural fields or 3D Gaussians 
without providing detailed explicit geometry.
\textit{Procedural and predefined-asset methods}~\cite{urbanworld,cityx,citypaint,citygenagent} 
offer predictable spatial placement but limit geometric complexity 
and diversity.
\textit{Object-level composition methods}~\cite{majutsucity} 
assemble independently generated assets, potentially compromising 
layout adherence and structural coherence.
\textit{Region- or block-level generation methods}~\cite{map2world,yocity} 
jointly synthesize geometry over larger spatial contexts, 
yet struggle to preserve fine-grained layout information 
and maintain structural coherence across regions.

\paragrapht{Geometry- and semantics-guided appearance generation.}
Due to the limited availability of high-quality textured urban assets, recent methods leverage pretrained diffusion priors for appearance synthesis. \emph{Proxy-guided methods}~\cite{infinicube, uniscene, xscene, urbanarchitect} use semantic occupancy, coarse geometry, or neural representations to guide image and video generation. In contrast, \emph{mesh-guided methods}~\cite{urbanworld, mess, citypaint, scenegenesis} render geometric or semantic conditions from meshes to guide appearance synthesis.  However, existing mesh-guided approaches rely on supplied meshes or geometry constructed through procedural rules and object assembly. In contrast, \ours generates semantic urban meshes directly from layout inputs, providing both geometric and semantic conditions for appearance generation.

\section{Preliminaries: TRELLIS.2}
\label{sec:prelim}

TRELLIS.2~\cite{trellis2} represents 3D assets with O-Voxel,
a sparse volumetric representation that stores geometric and
material attributes only at the occupied voxels of a
high-resolution grid. For efficient generation, sparse
compression VAEs encode these attributes into compact
structured latents (\slat{}). Geometry is then generated in a
coarse-to-fine manner by a cascade of two flow-matching models.

\paragrapht{Sparse structure generation.}
The first stage determines the spatial occupancy of the 3D asset.
A flow transformer generates a sparse structure latent 
$\hat{\mathbf{x}}^{\mathrm{ss}}_0 \in \mathbb{R}^{16^3\times 8}$, 
which is subsequently decoded into a $64^3$ binary occupancy grid.
The resulting occupied voxel positions define the spatial support 
for subsequent shape \slat{} generation.

\paragrapht{Shape \slat{} generation.}
The second stage generates fine-grained geometry at the occupied 
voxel positions determined by the first stage.
A sparse flow transformer generates the shape \slat{} 
$\mathbf{z}=\{(\mathbf{p}_i,\mathbf{z}_i)\}_i$, where 
$\mathbf{p}_i$ denotes an occupied voxel position and 
$\mathbf{z}_i \in \mathbb{R}^{32}$ its corresponding shape latent.
The shape decoder then maps these latents to O-Voxel geometric 
attributes, from which a mesh is extracted.
\section{Method}
\label{sec:method}

\begin{figure*}[t]
  \centering
  \includegraphics[width=\linewidth]{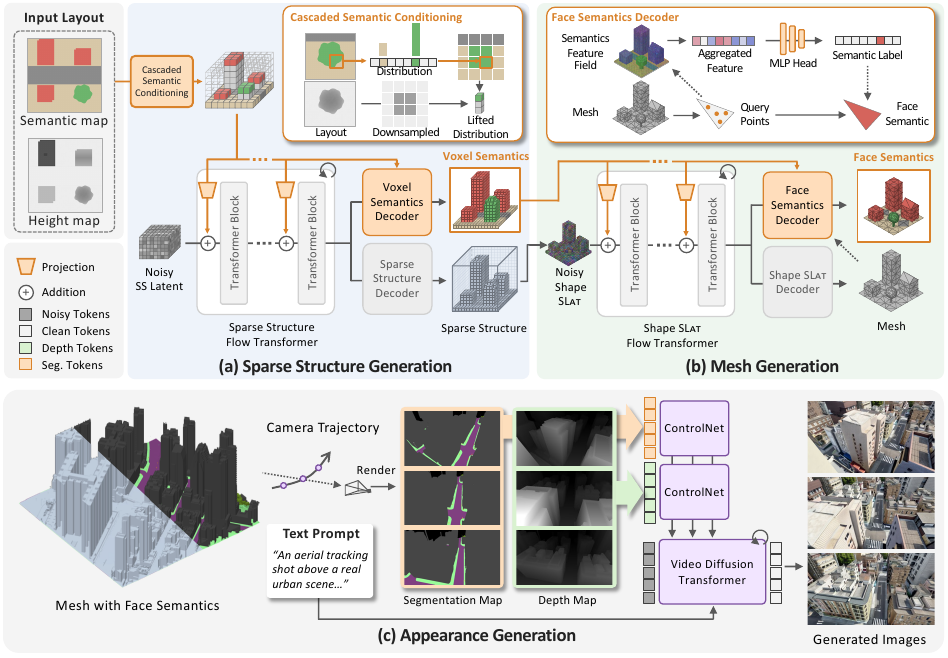}\vspace{-5pt}
  \caption{\textbf{Overview of \ours.} From a semantic layout and a height map, stage~1 generates the sparse structure of a chunk together with per-voxel class probabilities, and stage~2 generates the detailed shape conditioned on these probabilities and decodes a semantic label for every face. Overlapping chunks extend the mesh to larger areas. Depth and semantic maps rendered from this mesh guide video diffusion to produce realistic views of the generated scene.}
  \label{fig:pipeline}\vspace{-10pt}
\end{figure*}

Given a top-down urban layout consisting of a semantic
map $S \in \{0,\ldots,N_S-1\}^{W \times W}$ and a
height map $H \in \mathbb{R}^{W \times W}$, our goal
is to generate a 3D mesh $\mathcal{M}=(\mathcal{X},
\mathcal{F})$ with vertices $\mathcal{X}$ and a semantic
label $y_f$ for each face $f \in \mathcal{F}$.
Here, $W \times W$ denotes the input resolution,
and $N_S$ is the number of layout categories,
including empty.
The resulting semantic mesh enables photorealistic
appearance generation guided by depth and semantic
maps rendered along arbitrary camera trajectories.

Our framework builds upon TRELLIS.2~\cite{trellis2}, which generates a 3D shape in two stages: it first generates a coarse voxel structure and then generates detailed geometry on top of it. With \textit{\ourscond{}}, we provide semantic guidance to both stages, as illustrated in \cref{fig:pipeline}. In the first stage, we lift the semantic and height maps into the voxel grid to guide the coarse structure, and predict the semantic class of every generated voxel (\cref{sec:method_stage1}). In the second stage, these voxel semantics guide the generation of detailed geometry, and we predict the semantic class of every face of the resulting mesh (\cref{sec:method_stage2}). Finally, we render depth and semantic maps from this semantic mesh to guide a video diffusion model that synthesizes realistic appearance (\cref{sec:method_appearance}). We provide additional details in the supplementary material \ref{sec:suppl-meshgen}.

\subsection{Sparse Structure Generation with Voxel Semantics Decoding}
\label{sec:method_stage1}

\paragrapht{Sparse structure generation with {\ourscond}.}
\label{sec:method_layout_ss}
We lift the 2D input layout into a 3D categorical volume $\mathbf{L}$ aligned with the $64^3$ voxel grid. In each column, the voxel at the height given by the height map takes the semantic label of the corresponding pixel. The voxels above it are labeled \emph{empty}, and the voxels below it are labeled \emph{unknown}, so the model fills them in with its 3D prior. Since several layout pixels can fall into the same voxel, each voxel stores a histogram of their labels rather than a single label. We encode this volume to the resolution of the sparse structure (SS) latent ($16^3$), project it to the feature dimension, and add it to the hidden features before every transformer block of the SS flow transformer.

\paragrapht{Voxel semantics decoding.}
\label{sec:method_voxel_sem}
After the SS latent $\hat{\mathbf{x}}^{\text{ss}}_0$ is sampled, the coarse 3D structure of the chunk is fixed. The SS decoder maps it to a set of occupied voxels $\hat{\mathcal{V}}$, on which the second stage subsequently generates the shape \slat{}. We therefore predict semantics for these occupied voxels with a lightweight 3D convolutional decoder $g_\phi$. It takes the $\hat{\mathbf{x}}^{\text{ss}}_0$ concatenated with the lifted layout $\mathbf{L}$ pooled to the same resolution, processes them with residual 3D convolution blocks, and upsamples the features twice to the $64^3$ voxel grid, where a linear classifier predicts a class distribution for each occupied voxel $v$:
\begin{equation}
  \mathbf{p}_v = \operatorname{softmax}\big(g_\phi(\hat{\mathbf{x}}^{\text{ss}}_0, \mathbf{L})_v\big) \in \mathbb{R}^{N_\mathcal{S}-1}, \quad v \in \hat{\mathcal{V}},
  \label{eq:voxel_sem}
\end{equation}
We retain the full predicted semantic distribution $\mathbf{P}=\{\mathbf{p}_v\}_{v\in\hat{\mathcal{V}}}$ as a conditioning signal for subsequent mesh generation.

We train $g_\phi$ on latents encoded from ground-truth sparse structures and apply it to generated latents at inference. Since a voxel may contain surfaces of several classes, we use soft targets $\mathbf{q}_v$, where $q_{v,c}$ is the area fraction of class $c$ among the ground-truth mesh faces inside voxel $v$. As generated sparse structures deviate slightly from the ground truth, we also supervise a one-voxel shell $\mathcal{O}$ around the ground-truth voxels $\mathcal{V}$, assigning each shell voxel the target of its nearest ground-truth voxel. The loss combines a class-weighted soft cross-entropy with the Lovász-softmax loss~\cite{lovasz}, which serves as a surrogate for optimizing the per-class IoU:
\begin{equation}
  \begin{aligned}
    \mathcal{L}_{\mathrm{vox}}
    &= \frac{
      \sum_{v \in \mathcal{V}\cup\mathcal{O}}
      m_v\, w_{y_v}\operatorname{CE}(\mathbf{q}_v,\mathbf{p}_v)
    }{
      \sum_{v \in \mathcal{V}\cup\mathcal{O}} m_v
    } \\
    &\quad + \lambda\,\mathcal{L}_{\mathrm{Lov}}
    \big(\{(\mathbf{p}_v,y_v)\}_{v\in\mathcal{V}}\big).
  \end{aligned}
  \label{eq:voxel_loss}
\end{equation}
where $y_v = \arg\max_c q_{v,c}$, and $m_v$ is $1$ for ground-truth voxels and $0.3$ for shell voxels. The class weight $w_c$ is computed from the frequency $f_c$ of class $c$ in the training voxels~\cite{enet}, which compensates for rare classes.

\subsection{Mesh Generation with Face Semantics Decoding}
\label{sec:method_stage2}

\paragrapht{Shape \slat{} generation with {\ourscond{}}.}
\label{sec:method_sem_shape}
Given the occupied voxels $\hat{\mathcal{V}}$, the shape \slat{} flow transformer generates the shape \slat{}, whose tokens lie on a $32^3$ grid so that each token covers $2^3$ voxels. Such a region may contain several classes as well as empty space. We therefore summarize the voxel semantics of each token $t$ as a distribution $\bar{\mathbf{p}}_t \in \mathbb{R}^{N_\mathcal{S}}$ over the $N_\mathcal{S}$ classes including \emph{empty}, obtained by averaging $\mathbf{p}_v$ over the voxels of the token, with unoccupied voxels counted as empty. A small MLP embeds $\bar{\mathbf{p}}_t$, and a zero-initialized linear projection adds the embedding to the token features before every transformer block.

\paragrapht{Face semantics decoding.}
\label{sec:method_face_sem}
The shape \slat{} is first decoded into a triangle mesh. To obtain features for labeling its faces, we create a separate copy of the feature-processing and upsampling layers of the pretrained TRELLIS.2~\cite{trellis2} shape \slat{} decoder. This feature decoder follows a coarse-to-fine voxel hierarchy constructed from the mesh surface. It produces features at surface-intersecting voxels, which we query to classify mesh faces. At each decoder resolution, an embedding of the voxel semantics $\mathbf{P}$ is added through projections. For a supported surface query $x$, expressed in normalized local coordinates, a lightweight classifier $h_\psi$ predicts a class distribution from the interpolated feature $\mathbf{f}(x)$, the point position, and the componentwise absolute unit normal $|\mathbf{n}_x|$:

\begin{equation}
\mathbf{p}_x =
\operatorname{softmax}\big(h_\psi(\mathbf{f}(x), x, |\mathbf{n}_x|)\big).
\label{eq:face_sem}
\end{equation}
Each face takes the class with the highest aggregated probability over
its supported queries. Faces with no supported queries receive an unknown
label, distinct from the semantic classes.

During training, we use shape \slat{} encoded from ground-truth meshes
and ground-truth voxel semantics. We draw query points $\mathcal{Q}$ on
the ground-truth mesh surface: $75\%$ proportionally to face area, and
$25\%$ by first choosing a class uniformly among those present, to improve
the sampling of small structures.
Each point $x$ takes the label $y_x$ of its containing face. We apply
cross-entropy over the queries $\mathcal{Q}_{\mathrm{s}} \subseteq
\mathcal{Q}$ with valid feature interpolation support:
\begin{equation}
\mathcal{L}_{\mathrm{face}} =
-\frac{1}{|\mathcal{Q}_{\mathrm{s}}|}
\sum_{x \in \mathcal{Q}_{\mathrm{s}}} \log p_{x,y_x}.
\label{eq:face_loss}
\end{equation}
At inference, the decoder takes the generated shape \slat{} and the
predicted voxel semantics $\mathbf{P}$, using support constructed from
the decoded mesh.

\subsection{Geometry- and Semantics-Guided Appearance Generation}
\label{sec:method_appearance}
We synthesize realistic views of the generated semantic mesh using a video diffusion model that generates videos from spatial condition maps. Given a camera trajectory $\{\pi_t\}_{t=1}^{T}$, we render a depth map $\mathbf{D}_t$ and a semantic map $\mathbf{S}_t$ from the 3D mesh at each camera:
\begin{equation}
  \mathbf{D}_t = \mathcal{R}_{\mathrm{depth}}(\mathcal{M},\pi_t), \qquad
  \mathbf{S}_t = \mathcal{R}_{\mathrm{sem}}(\mathcal{M},\{y_f\},\pi_t),
  \label{eq:appearance_guidance}
\end{equation}
where $\mathcal{R}(\cdot)$ denotes the rendering operation. Since both maps are rendered from the same surface and camera, they provide spatially aligned semantic and geometric conditions to guide video generation. The model generates the frames from the two control videos and a text prompt $p$:
\begin{equation}
  \mathbf{I}_{1:T} = F_{\theta}\bigl(\mathbf{D}_{1:T},\mathbf{S}_{1:T},p),
  \label{eq:appearance_video}
\end{equation}
where $\theta$ denotes the model parameters. While the depth map specifies the shape of each surface, the semantic map specifies its class label, so that the model can synthesize class-appropriate appearance for realistic urban appearance generation.

\begin{figure*}[t]
  \centering
  \includegraphics[width=\textwidth]{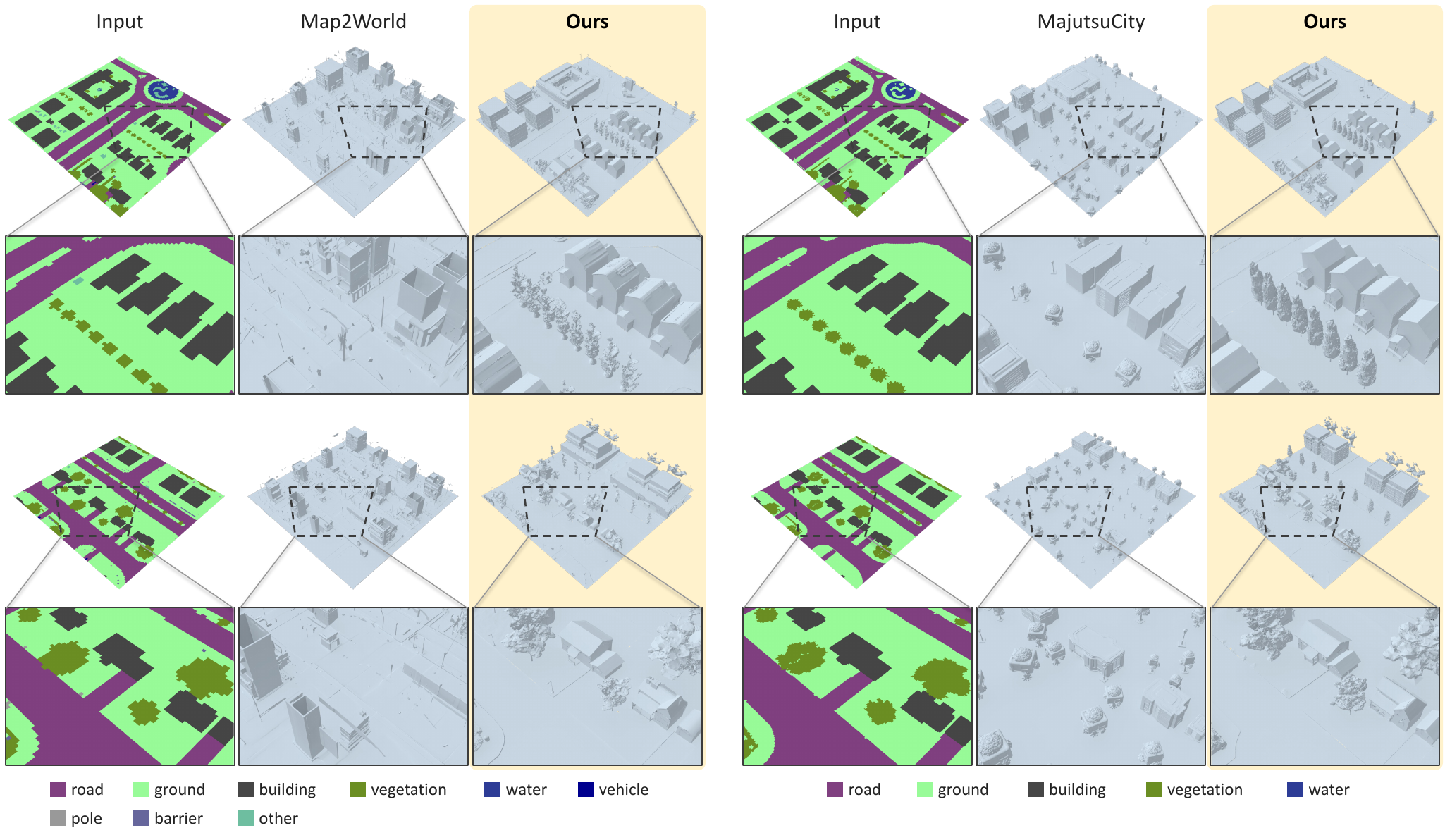}\vspace{-5pt}
  \caption{\textbf{Qualitative comparison of layout-conditioned geometry generation.} Each method is shown as an untextured mesh generated from the same input layout as in \cref{tab:layout_main}. Map2World~\cite{map2world} and MajutsuCity~\cite{majutsucity} deviate from the input layouts, whereas \ours{} generates detailed geometry that faithfully follows both the semantic and height maps.}
  \label{fig:qual_mesh}
\end{figure*}

\begin{table*}[t]
  \centering
  \footnotesize
  \setlength{\tabcolsep}{6pt}
  \caption{
    \textbf{Quantitative comparison of layout-conditioned geometry generation on complete urban scenes.}
    For each comparison, both methods use the same set of semantic categories.
    Spatial alignment, semantic correctness, and structural coherence are reported as pairwise win rates (\%) judged by GPT~\cite{gpt5.6} on five geometry-only views.
    Each judgment selects one result or a tie, so the win rates of a pair sum to 100\% minus the tie rate.
    Win rates are reported as mean $\pm$ std over three runs.
  }\vspace{-10pt}
  \begin{tabular}{@{}lccccc@{}}
    \toprule
    Method
      & \#Classes
      & Spatial Alignment\,$\uparrow$
      & Semantic Correctness\,$\uparrow$
      & Structural Coherence\,$\uparrow$
      & Height MAE (m)\,$\downarrow$ \\
    \midrule
    \multicolumn{6}{@{}l}{
      \scriptsize\color{black!65}\itshape In-domain
    } \\[-1pt]
    Map2World~\cite{map2world}
      & \multirow{2}{*}{11}
      & 0.0 $\pm$ 0.0
      & 2.6 $\pm$ 4.4
      & 23.1 $\pm$ 0.0
      & -- \\
    \textbf{\ours{} (Ours)}
      &
      & {\bfseries\boldmath 100.0 $\pm$ 0.0}
      & {\bfseries\boldmath 97.4 $\pm$ 4.4}
      & {\bfseries\boldmath 76.9 $\pm$ 0.0}
      & -- \\
    \cmidrule(lr){1-6}
    MajutsuCity~\cite{majutsucity}
      & \multirow{2}{*}{6}
      & 0.0 $\pm$ 0.0
      & 0.0 $\pm$ 0.0
      & 2.6 $\pm$ 4.4
      & 18.75 \\
    \textbf{\ours{} (Ours)}
      &
      & {\bfseries\boldmath 100.0 $\pm$ 0.0}
      & {\bfseries\boldmath 100.0 $\pm$ 0.0}
      & {\bfseries\boldmath 97.4 $\pm$ 4.4}
      & \textbf{1.29} \\
    \midrule
    \multicolumn{6}{@{}l}{
      \scriptsize\color{black!65}\itshape Out-domain
    } \\[-1pt]
    Map2World~\cite{map2world}
      & \multirow{2}{*}{11}
      & 0.0 $\pm$ 0.0
      & 0.0 $\pm$ 0.0
      & 3.3 $\pm$ 2.9
      & -- \\
    \textbf{\ours{} (Ours)}
      &
      & {\bfseries\boldmath 100.0 $\pm$ 0.0}
      & {\bfseries\boldmath 100.0 $\pm$ 0.0}
      & {\bfseries\boldmath 96.7 $\pm$ 2.9}
      & -- \\
    \cmidrule(lr){1-6}
    MajutsuCity~\cite{majutsucity}
      & \multirow{2}{*}{6}
      & 0.0 $\pm$ 0.0
      & 5.0 $\pm$ 8.7
      & 13.3 $\pm$ 10.4
      & 12.08 \\
    \textbf{\ours{} (Ours)}
      &
      & {\bfseries\boldmath 100.0 $\pm$ 0.0}
      & {\bfseries\boldmath 95.0 $\pm$ 8.7}
      & {\bfseries\boldmath 86.7 $\pm$ 10.4}
      & \textbf{0.46} \\
    \bottomrule
  \end{tabular}
  \vspace{-5pt}
  \label{tab:layout_main}
\end{table*}
\begin{table}[t]
  \centering
  \footnotesize
  \setlength{\tabcolsep}{4pt}
  \caption{
    \textbf{Quantitative comparison of appearance quality.}
    CLIP-IQA evaluates perceptual image quality,
    while FID measures distributional similarity to
    real urban images.
  }
  \begin{tabular}{@{}lcc@{}}
    \toprule
    Method & CLIP-IQA\,$\uparrow$ & FID\,$\downarrow$ \\
    \midrule
    Map2World~\cite{map2world}
      & 0.205 & 166.3 \\
    MajutsuCity~\cite{majutsucity}
      & \underline{0.520} & 216.3 \\
    UrbanWorld~\cite{urbanworld}
      & 0.292 & 239.4 \\
    CityDreamer~\cite{citydreamer}
      & 0.196 & 195.4 \\
    GaussianCity~\cite{gaussiancity}
      & 0.146 & 244.4 \\
    MeSS~\cite{mess}
      & 0.424 & \underline{150.0} \\
    \midrule
    \textbf{\ours{} (Ours)}
      & \textbf{0.609} & \textbf{122.1} \\
    \bottomrule
  \end{tabular}\vspace{-10pt}
  \label{tab:appearance_quality}
\end{table}
\begin{figure*}[t]
  \centering
  \includegraphics[width=\textwidth]{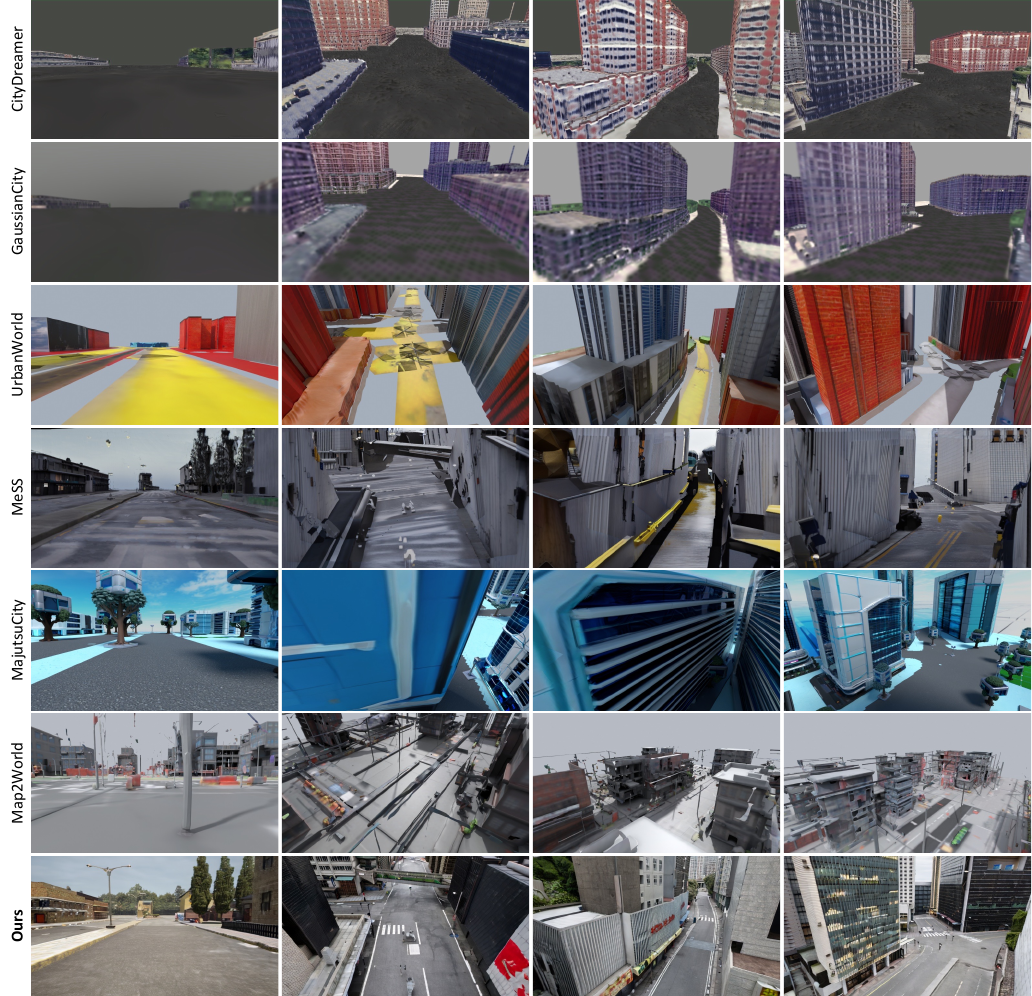}
  \caption{\textbf{Qualitative comparison of appearance along matched camera trajectories.} For each scene, frames from the same camera path are shown for each method. Our views are synthesized by a video diffusion model~\cite{cosmostransfer25} conditioned on the semantics and depth rendered from our generated mesh, yielding photorealistic frames that stay consistent with the generated geometry.}
  \label{fig:main_appearance}\vspace{-10pt}
\end{figure*}
\begin{figure*}[t]
  \centering
  \includegraphics[width=\textwidth]{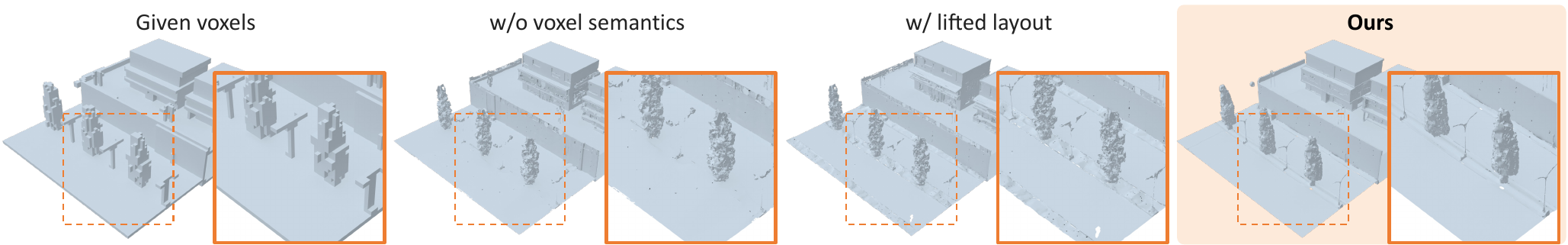}
  \caption{
  \textbf{Effect of {\ourscond{}}.}
  Given the same sparse structure (left), the variant without 
  semantic conditioning relies solely on occupancy, often producing 
  semantically ambiguous geometry.
  Conditioning on the lifted layout provides semantic cues but 
  lacks fine-grained 3D semantic information, resulting in incomplete 
  geometry.
  In contrast, \ours{} leverages decoded voxel semantics to generate 
  class-appropriate geometry, such as irregular tree canopies and poles, as highlighted in the zoomed-in views.}
  \vspace{-10pt}
  \label{fig:vox_sem_abl}
\end{figure*}
\begin{figure*}[t]
  \centering
  \includegraphics[width=\textwidth]{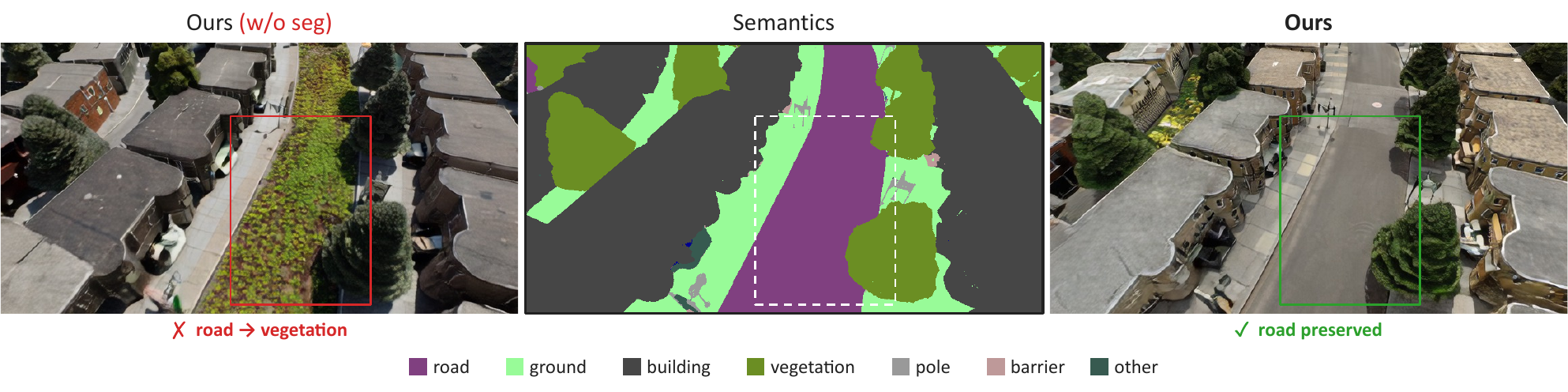}\vspace{-5pt}
  \caption{\textbf{Effect of semantic guidance for appearance.} With depth guidance alone, the video model must infer the class of each surface from its shape and synthesizes appearance that does not match the input semantics. Adding the semantic map rendered from our generated mesh lets the model synthesize class-appropriate appearance on each surface, so that the generated scene follows the input semantics.}
  \label{fig:seg_ablation}\vspace{-10pt}
\end{figure*}

\section{Experiments}
\label{sec:experiments}

We evaluate \ours{} in terms of layout faithfulness
and semantic prediction accuracy (Sec.~\ref{sec:exp_layout}),
appearance quality (Sec.~\ref{sec:exp_video}),
and the effectiveness of \textit{\ourscond{}}
(Sec.~\ref{sec:exp_ablation}).
We provide additional details in supplementary material \ref{sec:suppl-implementation}, including the training dataset, evaluation benchmarks, and evaluation protocols.

\subsection{Experimental Setup}
\label{sec:exp_setup}

\paragrapht{Implementation details.}
We build \ours{} upon TRELLIS.2~\cite{trellis2} and fine-tune its sparse structure and shape \slat{} flow transformers using LoRA~\cite{lora} with AdamW optimizer~\cite{adamw} on two NVIDIA A6000 GPUs. The two transformers are fine-tuned for 22k and 14k iterations with batch sizes of 48 and 64, respectively, while the voxel and face semantic decoders are trained for 10k and 2k iterations with batch sizes of 64 and 32, respectively. For appearance generation, we fine-tune Cosmos-Transfer2.5-2B~\cite{cosmostransfer25} using LoRA~\cite{lora} for 3.2k iterations with a batch size of 8 on four NVIDIA A6000 GPUs.

\paragrapht{Baselines.}
For geometry evaluation, we compare against two layout-conditioned methods that produce mesh outputs. MajutsuCity~\cite{majutsucity} composes object-level 3D assets according to a semantic layout with building heights, and Map2World~\cite{map2world} generates a 3D world from a semantic map with region-wise text prompts.

For appearance evaluation, we additionally compare against methods that generate urban scenes from layouts: CityDreamer~\cite{citydreamer} and GaussianCity~\cite{gaussiancity}, which render scenes with neural fields and 3D Gaussians, and UrbanWorld~\cite{urbanworld}, which textures layout-derived urban assets with diffusion priors. We also compare against MeSS~\cite{mess}, which synthesizes appearance for a given semantic urban mesh.

\paragrapht{Training dataset.}
For mesh generation, we construct our training and evaluation datasets from three urban mesh sources: CARLA~\cite{carla}, Open3DHK~\cite{open3dhk}, and SUM-Helsinki~\cite{sum}. We extract and unify their semantic categories and partition the scenes into 50 m × 50 m × 50 m chunks with 10 m overlap, each paired with top-down semantic and height maps at 512 × 512 resolution.

To train the appearance generation model, we collect video clips of urban scenes captured from both street-level and aerial views from BDD100K~\cite{bdd100k}, MatrixCity~\cite{matrixcity}, and UAVid~\cite{uavid}. We also construct a synthetic video dataset using the CARLA~\cite{carla} simulator. Depth and semantic maps are obtained by using Depth Anything 3~\cite{depthanything3} and SAM 3~\cite{Carion2025SAM3S}, respectively.

\paragrapht{Evaluation benchmark.}
Our benchmark comprises 33 urban scenes of $130{\times}130$\,m (16,900\,m$^2$) without a fixed upper height limit, divided into two splits. The \emph{In-domain} split contains 13 held-out scenes from CARLA~\cite{carla} and Open3DHK~\cite{open3dhk}, which provide ground-truth semantic meshes. The \emph{Out-domain} split contains 20 scenes from OpenStreetMap (OSM)~\cite{osm} cities outside Hong Kong and Helsinki, and evaluates how well each method generalizes to real-world layouts unseen during training. Since OSM provides no 3D meshes, this split has no ground truth meshes and is evaluated only with metrics that do not require it.

\paragrapht{Evaluation protocols.}
For layout faithfulness, we conduct pairwise evaluations across three criteria: spatial alignment, semantic correctness, and 
structural coherence. Following prior works~\cite{yocity,map2world,majutsucity}, we use GPT~\cite{gpt5.6} to assess each criterion perceptually.
We additionally measure building-height MAE for MajutsuCity~\cite{majutsucity}.

For semantic decoders, we evaluate the predicted voxel and face semantics using mIoU (mean Intersection over Union) and mAcc (mean Accuracy) on the \emph{In-domain} split using SS latent and shape \slat{} from ground-truth geometry. We compare against direct 2D layout lifting as a baseline.

For appearance generation, we report CLIP-IQA~\cite{clipiqa} and FID~\cite{fid}, using 25,000 real urban images from Mapillary Vistas~\cite{neuhold2017mapillary} as the reference set for FID.

\begin{table}[t]
  \centering
  \footnotesize
  \setlength{\tabcolsep}{4pt}
  \caption{\textbf{Semantic prediction accuracy of \ours{}.}
  Combining the SS latent with the lifted layout improves voxel
  semantic prediction, while voxel semantic conditioning further
  improves face semantic prediction.
  Values in parentheses indicate absolute improvements over
  the corresponding latent-only variants.}
  \label{tab:semantic_prediction}
  \resizebox{\columnwidth}{!}{%
  \begin{tabular}{@{}llcc@{}}
    \toprule
    Type & Method & mIoU (\%) $\uparrow$ & mAcc (\%) $\uparrow$ \\
    \midrule
    \multirow{3}{*}{Voxel}
      & 2D layout lifting 
      & 46.5 & 56.3 \\
      & SS Latent only 
      & \underline{62.2} & \underline{70.9} \\
      & \textbf{SS Latent + layout (Ours)}
      & \textbf{79.8}\,{\scriptsize\textcolor{green!50!black}{(+17.6)}}
      & \textbf{87.1}\,{\scriptsize\textcolor{green!50!black}{(+16.2)}} \\
    \midrule
    \multirow{3}{*}{Face}
      & 2D layout lifting 
      & 46.8 & 59.7 \\
      & Shape \slat{} only 
      & \underline{68.8} & \underline{75.3} \\
      & \textbf{Shape \slat{} + voxel sem. (Ours)}
      & \textbf{84.4}\,{\scriptsize\textcolor{green!50!black}{(+15.6)}}
      & \textbf{88.4}\,{\scriptsize\textcolor{green!50!black}{(+13.1)}} \\
    \bottomrule
  \end{tabular}%
  }\vspace{-5pt}
\end{table}

\subsection{Layout-Conditioned Semantic Urban Mesh Generation}
\label{sec:exp_layout}
\paragrapht{Layout faithfulness.}
As shown in \cref{tab:layout_main}, \ours{} is strongly preferred over both baselines across all three criteria and on both splits. Map2World~\cite{map2world} relies on region-wise prompts, which provide limited control over fine-grained layout adherence and structural coherence across regions.
MajutsuCity~\cite{majutsucity} assembles individually plausible building assets, but their footprints and heights only loosely follow the input layout, as reflected in its lower spatial alignment scores and substantially higher building height MAE.
These trends are also evident in \cref{fig:qual_mesh}, where \ours{} generates detailed and structurally coherent geometry 
that faithfully follows both semantic and height maps. The consistent preference on the \emph{Out-domain} split further 
demonstrates the ability of \ours{} to generalize to real-world layouts unseen during training.

\paragrapht{Semantic decoding.}
As shown in \cref{tab:semantic_prediction}, direct 2D layout lifting performs poorly at both levels, as top-down layouts cannot capture the semantics of underlying surfaces, such as roads under bridges or ground beneath tree canopies.
While 3D latents alone improve semantic prediction, incorporating layout information at the voxel level and voxel semantics at the face level yields substantial further improvements.
These results support the effectiveness of \textit{\ourscond{}}, highlighting the benefit of progressively integrating semantic information across 3D representations.
We provide qualitative examples of predicted semantic urban meshes in \cref{fig:suppl_semmesh1}.

\subsection{Appearance Generation}
\label{sec:exp_video}

As shown in \cref{tab:appearance_quality}, \ours{} achieves competitive
appearance quality in terms of CLIP-IQA and FID. The qualitative results in \cref{fig:main_appearance} demonstrate that our
generated semantic meshes provide effective geometric and semantic
guidance for photorealistic appearance generation along camera
trajectories.

\subsection{Ablation Studies}
\label{sec:exp_ablation}

\paragrapht{Effect of {\ourscond{}}.}
We evaluate the effect of semantic conditioning on shape \slat{} 
generation by comparing \ours{} with two variants: one without semantic conditioning and one conditioned directly on the lifted layout, using identical generated sparse structures.
GPT~\cite{gpt5.6} ranks the resulting meshes across both benchmark splits using the same criteria and geometry-only views as in \cref{sec:exp_layout}.
As shown in \cref{tab:abl_voxsem_gpt}, layout conditioning improves all three metrics over the unconditioned variant, while incorporating decoded voxel semantics yields further improvements.
These results support the effectiveness of progressively integrating semantic information through \textit{\ourscond{}}.
Qualitative results (\cref{fig:vox_sem_abl}) further illustrate its benefit in generating class-specific geometry, such as irregular vegetation canopies and street pole structures.

\begin{table}[t]
  \centering
  \footnotesize
  \setlength{\tabcolsep}{3pt}
  \caption{
    \textbf{Effect of voxel semantics on shape \slat{} generation.}
    Mean rank (1--3) when GPT~\cite{gpt5.6} ranks \ours{} together with two variants that use identical voxels: one trained without voxel semantics and one conditioned only on the layout.
    \ours{} achieves the best rank in all three metrics.
  }
  \begin{tabular}{@{}lccc@{}}
    \toprule
    Method
      & Spatial\,$\downarrow$
      & Semantic\,$\downarrow$
      & Structural\,$\downarrow$ \\
    \midrule
    w/o Voxel Semantics
      & 2.45
      & 2.53
      & 2.50 \\
    Layout Only
      & \underline{1.89}
      & \underline{2.02}
      & \underline{2.08} \\
    \textbf{\ours{} (Ours)}
      & \textbf{1.65}
      & \textbf{1.45}
      & \textbf{1.42} \\
    \bottomrule
  \end{tabular}\vspace{-5pt}
  \label{tab:abl_voxsem_gpt}
\end{table}

\paragrapht{Effect of semantic guidance for appearance.}
\begin{table}[t!]
  \centering
  \footnotesize
  \setlength{\tabcolsep}{6pt}
  \caption{
    \textbf{Effect of semantic guidance on appearance synthesis.}
    Semantic guidance is dropped for the ablated variant, while \ours{} incorporates both semantic and depth guidance.
  }
  \begin{tabular}{@{}lcc@{}}
    \toprule
    Method & CLIP-IQA\,$\uparrow$ & FID\,$\downarrow$ \\
    \midrule
    w/o Semantics
      & 0.580 & 127.2 \\
    \textbf{\ours{} (Ours)}
      & \textbf{0.606} & \textbf{126.0} \\
    \bottomrule
  \end{tabular}\vspace{-10pt}
  \label{tab:abl_semantic_guidance}
\end{table}
We evaluate the effect of semantic guidance on the \emph{In-domain} split by removing semantic conditioning while retaining depth and text conditioning.
As shown in \cref{tab:abl_semantic_guidance}, incorporating semantic guidance modestly improves both CLIP-IQA and FID.
More importantly, the qualitative results in \cref{fig:seg_ablation} show that semantic guidance enables the model to synthesize class-appropriate appearances that better adhere to the underlying mesh semantics.

\section{Conclusion}
\label{sec:conclusion}
We presented \ours{}, a framework for generating detailed semantic 
urban meshes directly from top-down semantic and height maps.
Our \textit{\ourscond{}} progressively integrates semantic conditioning 
and decoding across 3D generation stages, enabling the generation 
of detailed geometry with surface-aligned semantics.
The resulting semantic meshes provide effective geometric and semantic 
guidance for photorealistic appearance generation with video diffusion models.
Extensive experiments across diverse urban layouts demonstrate improved 
layout adherence, structural coherence, and semantic prediction accuracy, 
highlighting the potential of \ours{} for controllable urban scene generation.

\FloatBarrier
\clearpage
\newpage
{
  \small
  \bibliographystyle{ieeenat_fullname}
  \bibliography{main}
}


\maketitlesupplementary
\appendix
This supplementary material provides further details and additional results of \ours{}, organized as follows.
\begin{itemize}
  \item \textbf{\ref{sec:suppl-implementation}}~Implementation Details: Details of the data, models, benchmark, and evaluation.
  \begin{itemize}
    \item \textbf{\ref{sec:suppl-dataset}}~Training Data for Mesh Generation: Data sources, columns and chunks, semantic and height maps, and the unified label set.
    \item \textbf{\ref{sec:suppl-meshgen}}~Semantic Mesh Generation: \ourscond{} and sampling, the semantic decoders, scalable scene generation, and training.
    \item \textbf{\ref{sec:suppl-appearance}}~Appearance Generation: Training data, fine-tuning, and inference of the video diffusion model.
    \item \textbf{\ref{sec:suppl-benchmark}}~Evaluation Benchmark: In-domain and out-domain splits and the input resolution.
    \item \textbf{\ref{sec:suppl-protocols}}~Evaluation Protocols: Inputs of the compared methods, pairwise geometry evaluation with a GPT judge, other geometry metrics, and appearance evaluation.
  \end{itemize}
  \item \textbf{\ref{sec:suppl-results}}~Additional Experimental Results: Results that complement the experiments of the main paper.
  \begin{itemize}
    \item \textbf{\ref{sec:suppl-layout}}~Layout-Conditioned Mesh Generation: Geometric realism compared with height map extrusion and additional qualitative comparisons.
    \item \textbf{\ref{sec:suppl-appearance-results}}~Appearance Generation: Additional qualitative comparisons and text-controlled appearance.
    \item \textbf{\ref{sec:suppl-ablation}}~Ablation Studies: Additional examples of the effects of voxel semantics conditioning and of semantic guidance for appearance.
  \end{itemize}
  \item \textbf{\ref{sec:suppl-application}}~Downstream Applications: Driving simulation and urban analysis on generated semantic meshes.
  \item \textbf{\ref{sec:suppl-limitation}}~Limitations and Future Work: Thin structures, rare classes, and architectural styles, with future directions.
\end{itemize}

\section{Implementation Details}
\label{sec:suppl-implementation}
\label{secA}

\subsection{Training Data for Mesh Generation}
\label{sec:suppl-dataset}
We build the training data for mesh generation from three urban mesh sources and convert them into a common format.
Each sample is a chunk paired with a top-down semantic map, a height map, a ground-truth mesh with face semantic labels, and a ground-truth voxel grid with voxel semantic labels.
\cref{tab:suppl_dataset_stats} summarizes the resulting dataset.

\paragrapht{Data sources.}
CARLA~\cite{carla} is an open driving simulator built from hand-modeled assets.
We extract the static meshes from the assets of CARLA 0.9.15.
Each face takes the semantic tag that CARLA assigns to its asset, which is also used by the segmentation camera of the simulator.
Open3DHK~\cite{open3dhk} is the 3D visualization map of Hong Kong released by the Lands Department, which models buildings, infrastructure, terrain, vegetation, and water bodies as separate objects.
Each face takes the feature type of its object, and infrastructure objects are further divided by their sub-type into roads, bridges, footbridges, railways, highways, elevated roads, and tunnels.
Street lamps, traffic lights, and traffic signs are stored inside the road surface mesh without an explicit class label, so we group their connected parts and classify each group with simple shape rules.
SUM-Helsinki~\cite{sum} is a photogrammetric mesh of Helsinki whose faces are annotated with six classes, ground, vegetation, building, water, car, and boat, together with an unclassified label.
\begin{table}
  \centering
  \footnotesize
  \setlength{\tabcolsep}{4pt}
  \caption{\textbf{Statistics of the training dataset for mesh generation.} A column is a $50{\times}50$\,m footprint, and its chunks are the $50$\,m cubes stacked over it. Area is the union of the column footprints in km$^2$.}
  \label{tab:suppl_dataset_stats}
  \begin{tabular}{@{}llrrrr@{}}
    \toprule
    & & \multicolumn{3}{c}{Chunks} & \\
    \cmidrule(lr){3-5}
    Source & Type & Train & Val & Test & Area \\
    \midrule
    CARLA~\cite{carla}        & Synthetic & 13,885 & 370   & 311   & 15.8 \\
    Open3DHK~\cite{open3dhk}     & Real      & 16,039 & 2,039 & 2,189 & 16.9 \\
    SUM-Helsinki~\cite{sum} & Real      & 784    & 276   & 272   & 2.4 \\
    \midrule
    Total        & --        & 30,708 & 2,685 & 2,772 & 35.1 \\
    \bottomrule
  \end{tabular}\vspace{-5pt}
\end{table}

\paragrapht{Columns and chunks.}
We generate geometry in units of the $50{\times}50{\times}50$\,m cubes described in \cref{sec:exp_setup}, which we refer to as \emph{chunks}.
Each chunk is a cube of edge $E=50$\,m whose floor lies at height $z_0$ above the floor of its column.
Chunks that share the same $50{\times}50$\,m footprint form a \emph{column}, in which they are stacked upward from the floor of the column with a vertical overlap, so that a tall structure spans several chunks.
We cut every scene into columns with a $50{\times}50$\,m footprint on a $40$\,m grid, so that adjacent columns overlap by $10$\,m.
We discard columns that contain no building, and we keep an upper chunk only when it contains enough geometry.
We also remove CARLA columns containing roofless high-rise assets, whose empty interiors are visible from above.
We split CARLA and Open3DHK into spatially separate regions while balancing the types of urban areas across the splits, and SUM-Helsinki follows its official split information.
Training columns that overlap a validation or test column are removed, so that the splits do not overlap.

\paragrapht{Semantic and height maps.}
For each column, we compute the semantic map $\mathcal S$ and the height map $\mathcal H$ at $512{\times}512$ resolution directly from the ground-truth mesh by ray casting.
From the center of each pixel, we cast a vertical ray downward from above the highest geometry of the column and take its first hit.
The height map stores the height of the hit point above the column floor, and the semantic map stores the class of the hit face.
Pixels whose ray hits nothing are labeled empty.
Each chunk uses the maps of its column, with heights measured from its own floor (\cref{eq:suppl_lift}).

\paragrapht{Unified label set.}
\begin{table*}[t]
  \centering
  \footnotesize
  \setlength{\tabcolsep}{5pt}
  \caption{\textbf{Unified label set.} Each source class is mapped to one of the 10 semantic classes. Pixels and voxels without any surface are labeled \emph{empty}. A dash indicates that the source has no corresponding class. $^\dagger$Open3DHK \emph{Generic} faces are first reassigned to the class indicated by GIS data or by the surrounding objects, and only the remaining ones are mapped to ground.}
  \label{tab:suppl_labels}
  \begin{tabular}{@{}rl p{5.6cm} p{4.4cm} p{2.6cm}@{}}
    \toprule
    ID & Class & CARLA & Open3DHK & SUM-Helsinki \\
    \midrule
    0  & Empty          & -- & -- & -- \\
    1  & Road           & Roads, RoadLines & Road & Ground \\
    2  & Ground         & Sidewalks, Terrain, Ground & Generic$^\dagger$, Terrain & -- \\
    3  & Building       & Buildings & Building & Building \\
    4  & Vegetation     & Vegetation & Vegetation & Vegetation \\
    5  & Water          & Water & Waterbody & Water \\
    6  & Infrastructure & Bridge, RailTrack & Bridge, Footbridge, Elevated road, Highway, Railway, Tunnel/subway, Tunnel portal & -- \\
    7  & Vehicle        & Car, Truck, Bus, Train, Motorcycle, Bicycle, Rider & -- & Car, Boat \\
    8  & Pole           & Poles, TrafficLight, TrafficSign & Street lamp, Traffic light, Traffic sign & -- \\
    9  & Barrier        & Walls, Fences, GuardRail & -- & -- \\
    10 & Other          & Static, Dynamic, Pedestrians, Other & Misc.\ infrastructure & Unclassified \\
    \bottomrule
  \end{tabular}\vspace{-5pt}
\end{table*}
Each dataset source defines its semantic labels differently, so we map them to a unified set of $N_{\mathcal{S}} = 11$ composed of 10 semantic labels and \emph{empty}, as listed in \cref{tab:suppl_labels}.
We merge source labels that describe the same kind of surface, for instance, `road lines' into `road', and `sidewalks' and `terrain' into `ground'.
We also group thin or rare structures by their role, so that bridges, elevated roads, railways, and tunnels form `infrastructure', poles, traffic lights, and traffic signs form `pole', and walls, fences, and guard rails form `barrier'.
SUM-Helsinki does not separate roads from other ground, so its ground class maps to road.
Open3DHK labels many surfaces as `generic'. We reassign such a face to the class indicated by GIS data or by the objects around it, and map the remaining generic faces to ground. Where an Open3DHK terrain face lies over or level with a road face, we label it road.

\subsection{Semantic Mesh Generation}
\label{sec:suppl-meshgen}

\subsubsection{\ourscond{} and Sampling}
\label{sec:suppl-ssgen}

\paragrapht{Layout lifting.}
The input maps have $W=512$, so one pixel covers about $10$\,cm.
The sparse structure is a $64^3$ voxel grid with voxel size $\delta=E/64\approx0.78$\,m, so each voxel covers $8\times8$ pixels horizontally. After SS latent encoding, each cell of the $16^3$ SS latent corresponds to $4^3$ voxels.
We first lift every pixel $u$ to a vertical stack of voxel labels.
With the surface voxel index $z_u=\lfloor(\mathcal H(u)-z_0)/\delta\rfloor$,
\begin{equation}
  \ell_u(z)=
  \begin{cases}
    \mathcal S(u), & z=z_u,\\
    0, & z>z_u,\\
    \texttt{unk}, & z<z_u,
  \end{cases}
  \qquad z=0,\ldots,63,
  \label{eq:suppl_lift}
\end{equation}
where label $0$ denotes \emph{empty} and \texttt{unk} denotes \emph{unknown}.
This yields a $512\times512\times64$ label volume, which keeps the map resolution horizontally and the voxel resolution vertically.
We average it over every $8\times8\times1$ block into $\mathbf L\in[0,1]^{64^3\times(N_\mathcal S+1)}$, which stores, for every voxel, the fractions of the $N_\mathcal S$ classes including \emph{empty} and one additional \emph{unknown}.
We then encode $\mathbf L$ with a sparse structure encoder initialized from the pretrained TRELLIS~\cite{trellis} VAE encoder, whose latent space TRELLIS.2~\cite{trellis2} shares.
We widen its input layer to $N_\mathcal S+1$ channels, remove its output layer, and fine-tune it together with the generator.
The resulting feature volume $\mathbf L'\in\mathbb R^{16^3\times512}$ is aligned with the $16^3$ latent grid, and a small MLP maps each cell to the layout condition added to every transformer block.

\paragrapht{Chunks above the ground.}
Heights in \cref{eq:suppl_lift} are measured from the floor of each chunk, so chunks stacked above the ground, such as the upper parts of a tall building, see only their own part of the layout.
A pixel whose surface lies below the floor ($z_u<0$) or that has no surface yields an all-empty stack, and a pixel whose surface lies above the chunk top ($z_u\geq64$) yields an all-unknown stack.
Regions extending above the chunk top therefore appear as all-unknown, obscuring where their boundaries pass through the chunk.
We thus mark the boundaries of such regions.
For pixels within one voxel of the region boundary, the top voxel ($z=63$) takes the pixel class instead of \texttt{unk}, forming a ring of labeled voxels on the top layer of each affected chunk.

\paragrapht{Condition injection and guidance.}
We use same conditioning mechanism for sparse structure (SS) and shape \slat{} generation process.
Each flow transformer model receives one condition vector per element, $\mathbf L'_{\mathbf j}$ for every SS latent cell $\mathbf j$ during SS generation and $\bar{\mathbf p}_t$ for every token $t$ during shape \slat{} generation.
An MLP embeds this vector once, and a zero-initialized linear projection per block adds the embedding to the hidden feature of the same element before every transformer block.
The image cross-attention of TRELLIS.2~\cite{trellis2} is kept in both flows, but it receives the null condition of TRELLIS.2 (all-zero tokens) during both fine-tuning and sampling, since the image condition is replaced by \ourscond{}.
During fine-tuning, we drop the condition with probability $0.1$ by removing its term from every block. During sampling, we apply classifier-free guidance~\cite{cfg} with:
\begin{equation}
  \tilde{\mathbf v}=\mathbf v_\theta(\mathbf x_\tau,\tau,\varnothing)+w\big(\mathbf v_\theta(\mathbf x_\tau,\tau,\mathbf c)-\mathbf v_\theta(\mathbf x_\tau,\tau,\varnothing)\big),
  \label{eq:suppl_cfg}
\end{equation}
where $\mathbf c$ is $\mathbf L'$ or $\{\bar{\mathbf p}_t\}$ and $\tau \in \mathrm [0, 1]$ denotes a noise level of diffusion process. We use guidance scale of $w=3$, following original implementation of TRELLIS.2.

\subsubsection{Semantic Decoders}
\label{sec:suppl-semdec}

\paragrapht{Voxel semantic decoder.}
\begin{figure*}[t]
  \centering
  \includegraphics[width=0.8\textwidth]{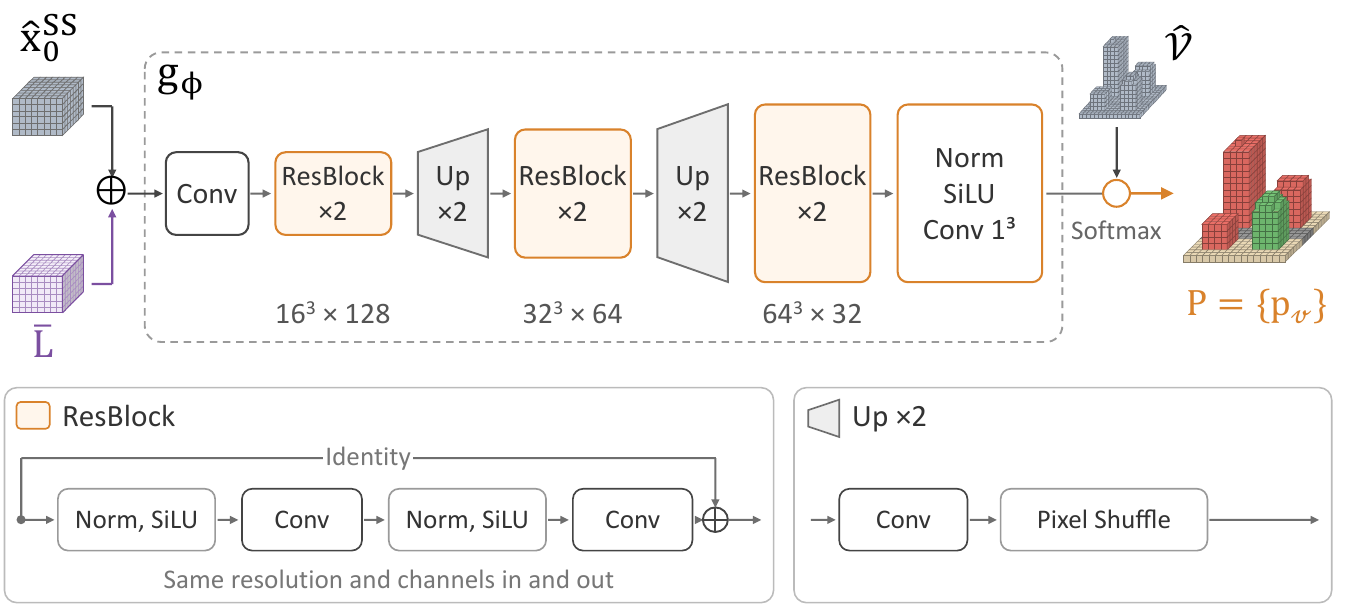}\vspace{-5pt}
  \caption{\textbf{Architecture of the voxel semantic decoder $g_\phi$.} The SS latent $\hat{\mathbf x}^{\text{ss}}_0$ and the pooled lifted layout $\bar{\mathbf L}$ are concatenated at $16^3$ and upsampled twice to the $64^3$ voxel grid. The numbers below the blocks give the resolution and the number of channels. The softmax is taken only at the occupied voxels $\hat{\mathcal V}$ decoded from the SS latent, which yields the voxel semantics $\mathbf P$.}
  \label{fig:suppl_voxdec}\vspace{-10pt}
\end{figure*}
\cref{fig:suppl_voxdec} shows the architecture of $g_\phi$, which is built from the residual and upsampling blocks of the SS decoder of TRELLIS.2~\cite{trellis2}.
The input stacks the 8 channels of $\hat{\mathbf x}^{\text{ss}}_0$ and the $N_\mathcal S+1$ channels of average-pooled lifted layout $\bar{\mathbf L}$, and a $3^3$ convolution maps it to 128 channels at $16^3$.
Each resolution applies two residual blocks, and each upsampling block applies a $3\times 3\times 3$ 3D convolution followed by a 3D pixel shuffle~\cite{pixelshuffle}, which reduces the width to 64 channels at $32^3$ and 32 channels at $64^3$.
All normalization layers are layer normalizations over the channels, and the second convolution of each residual block is initialized to zero, so that every residual block starts as an identity mapping.
The decoder predicts logits over the dense $64^3$ grid, and we read them only at the occupied voxels $\hat{\mathcal V}$ in \cref{eq:voxel_sem}.
Since every voxel in $\hat{\mathcal{V}}$ is occupied, $g_\phi$ predicts logits only for the $N_S-1$ non-empty semantic classes.
For shape SLAT conditioning, we extend $p_v$ to an $N_S$-dimensional distribution by adding an empty entry fixed to zero, while unoccupied voxels are represented by a one-hot empty vector.

\paragrapht{Face semantic decoder.}
\begin{figure*}[t]
  \centering
  \includegraphics[width=0.8\textwidth]{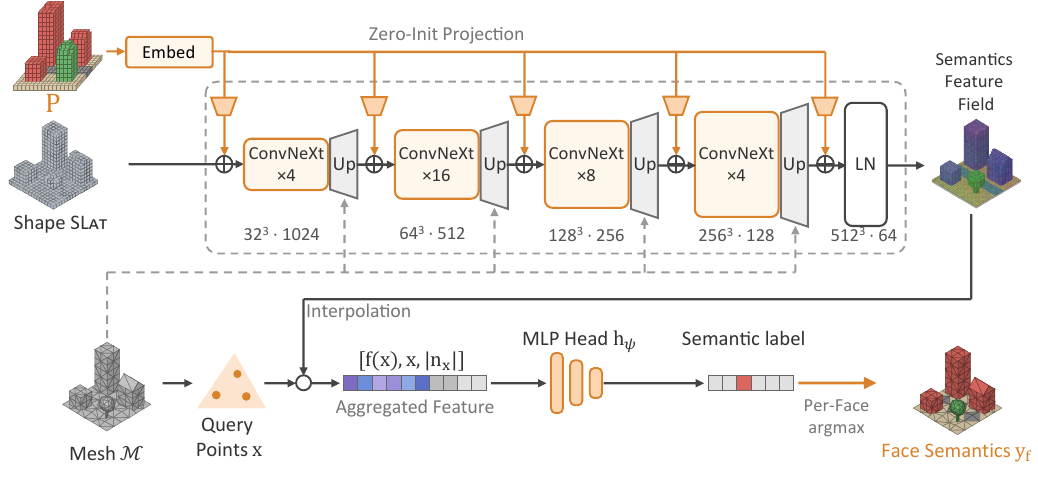}\vspace{-5pt}
  \caption{\textbf{Architecture of the face semantic decoder.} A copy of the TRELLIS.2~\cite{trellis2} shape decoder upsamples the shape \slat{} from $32^3$ to $512^3$ along the voxel hierarchy of the mesh $\mathcal M$ (dashed arrows), and the embedding of the voxel semantics $\mathbf P$ is added at every resolution. The numbers below the blocks give the resolution and the number of channels. Each query point $x$ on the mesh is classified from its interpolated feature, position, and absolute normal. Each face is assigned the class with the highest aggregated probability over its query points.}
  \label{fig:suppl_facedec}\vspace{-10pt}
\end{figure*}
\cref{fig:suppl_facedec} shows the architecture of the face semantic decoder.
To build the semantic feature field, the decoder upsamples the shape \slat{} from the $32^3$ tokens to $512^3$ with the blocks of the TRELLIS.2~\cite{trellis2} shape \slat{} decoder.
At each resolution, it keeps only the voxels that contain the mesh surface, which we obtain by voxelizing the mesh at $512^3$.
The voxel semantics $\mathbf P$ are embedded by two $1{\times}1{\times}1$ convolutions, resampled to each resolution, and added to the features through the zero-initialized projections.
At inference, the decoded mesh may cross voxels outside $\hat{\mathcal V}$, so each $64^3$ voxel that the mesh crosses takes $\mathbf p_v$ of the nearest occupied voxel within two voxels.
The result is a 64-channel feature field on the $512^3$ surface voxels.

To label a face, we query it at four fixed points, its centroid and the three points with barycentric coordinates $(0.6,0.2,0.2)$ and their permutations.
Each point reads the semantic feature field by trilinear interpolation over the surface voxels around it and is classified by $h_\psi$ in \cref{eq:face_sem}.
The face takes the class with the highest sum of these probabilities, each weighted by its interpolation weight, and a face whose points all fall outside the field receives the \emph{unknown} label.
During training, we draw 16,384 query points on the ground-truth surface of each chunk, $75\%$ proportionally to face area and $25\%$ from uniformly chosen classes, as described in \cref{sec:method_face_sem}.

\subsubsection{Scalable Scene Generation}
\label{sec:suppl-scalable}

All $130{\times}130$\,m benchmark scenes are generated in this way, following the MultiDiffusion~\cite{multidiffusion} recipe of GenRecon~\cite{genrecon} for scenes larger than a chunk.
We tile the scene horizontally with chunk-sized windows that overlap by at least four sparse structure (SS) latent cells ($12.5$\,m).
Since the scenes have no upper height limit, we also tile them vertically.
As long as the layout has surfaces above the top of a window, another window is stacked on it, overlapping it by four cells ($12.5$\,m) as horizontal neighbors do.
Each window lifts its own crop of the layout relative to its floor (\cref{eq:suppl_lift}), so a stacked window sees only the part of the layout that reaches its height range, as in the chunks above the ground (\cref{sec:suppl-ssgen}).
We sample the initial noise once for the whole scene and give each window its crop, so that overlapping windows start from the same noise in their shared region.
At every denoising step, each window predicts the velocity of its crop of the scene latent, and the predictions of overlapping windows are merged into one velocity per element before the scene latent is updated.
Every window therefore reads the same merged latent at the next step.
Denoting by $\mathcal K(\cdot)$ the set of windows containing an element and by $(\cdot)^{(k)}$ the output of window $k$, we conduct merging for each generation stage as follows.
\begin{itemize}
  \item \emph{Sparse structure}: at every Euler step, each window predicts the guided velocity of \cref{eq:suppl_cfg}, and we average the velocities of each cell $\mathbf j$ over $\mathcal K(\mathbf j)$ before updating the scene latent.
  \item \emph{Voxel semantics}: each window applies $g_\phi$ to its crop of $\hat{\mathbf x}^{\text{ss}}_0$ and $\bar{\mathbf L}$, and we average the predictions of each voxel, $\mathbf p_v=\frac{1}{|\mathcal K(v)|}\sum_{k\in\mathcal K(v)}\mathbf p_v^{(k)}$, before computing $\bar{\mathbf p}_t$.
  \item \emph{Shape \slat{}}: at every step, each window predicts the velocity of its tokens, and each token $t$ takes the velocity of the window whose center $\mathbf o_k$ is nearest to its position $\mathbf r_t$, $\mathbf v_t=\mathbf v_t^{(k^\ast)}$ with $k^\ast=\arg\min_{k\in\mathcal K(t)}\lVert\mathbf r_t-\mathbf o_k\rVert_2$. The merged shape \slat{} is decoded jointly into a single scene mesh.
  \item \emph{Face semantics}: each window runs the face semantic decoder on its tokens, with its crop of the scene mesh as the support, and we blend the query predictions with a boundary taper,
  \begin{equation}
  \begin{aligned}
    \mathbf p_x
    &= \frac{\sum_{k\in\mathcal K(x)}\omega_k(x)\,\mathbf p_x^{(k)}}
            {\sum_{k\in\mathcal K(x)}\omega_k(x)},\\
    \omega_k(x)
    &= \prod_{i=1}^{3}\operatorname{s}\!\Big(
       \min\big(\tfrac{d_{k,i}(x)}{r},1\big)\Big),
  \end{aligned}
  \label{eq:suppl_face_blend}
  \end{equation}
  where $d_{k,i}(x)$ is the distance from $x$ to the nearer face of window $k$ along axis $i$, $\operatorname{s}(a)=3a^2-2a^3$ is the smoothstep function, and $r=10$\,m. Each face $f$ then takes its label $y_f$ from the merged $\mathbf p_x$ of its queries, as in \cref{eq:face_sem}.
\end{itemize}

\subsubsection{Training}
\label{sec:suppl-training}

\paragrapht{Flow transformers.}
Both flow transformers are trained with the flow matching paradigm~\cite{lipman2022flow}, following TRELLIS.2~\cite{trellis2}.
Given a clean latent $\mathbf x_0$ and Gaussian noise $\boldsymbol\epsilon$, we form $\mathbf x_\tau=(1-\tau)\mathbf x_0+\tau\boldsymbol\epsilon$ and train the transformer to predict the velocity $\boldsymbol\epsilon-\mathbf x_0$ with a mean squared error.
The targets are latents encoded from the ground-truth chunks with the pretrained VAEs of TRELLIS.2.

We keep the pretrained weights of sparse structure and shape \slat{} flow transformers of TRELLIS.2~\cite{trellis2}.
We add LoRA~\cite{lora} adapters of rank $8$ and scale $\alpha=16$ to the query, key, value, and output projections of every attention layer, and train them together with the newly added condition modules, \ie, the embedding MLP and the zero-initialized projections.
We use AdamW~\cite{adamw} with $\beta=(0.9,0.95)$, a learning rate of $3\times10^{-5}$ without weight decay for the LoRA weights, and a learning rate of $10^{-4}$ with a weight decay of $0.01$ for the condition modules.
The learning rate is warmed up linearly over 4k iterations for the sparse structure and 2k iterations for the shape \slat{}, and then kept constant.
We train with bfloat16 mixed precision and adaptive gradient clipping, and sample with the exponential moving average of the weights with a decay of $0.9995$.

\paragrapht{Semantics decoders.}
The voxel semantic decoder is trained from scratch with AdamW, a learning rate of $3\times10^{-4}$, a weight decay of $0.01$, and a linear warmup of 1k iterations, using the same rotation and flip augmentation as the sparse structure.
The class weight in \cref{eq:voxel_loss} is $w_c=\min\big(1/\ln(1.02+f_c),\,50\big)$~\cite{enet}, and the Lov\'asz-softmax loss has the same weight as the cross-entropy.

The face semantic decoder is initialized from the pretrained shape decoder of TRELLIS.2~\cite{trellis2}, and all of its layers are fine-tuned with AdamW, a learning rate of $10^{-4}$, a weight decay of $10^{-4}$, and a cosine schedule that decays to $0.1$ of the initial rate after a warmup of 100 iterations.

\subsection{Appearance Generation}
\label{sec:suppl-appearance}

\paragrapht{Dataset construction.}
We collect video clips of urban scenes captured from both street-level and aerial viewpoints from BDD100K~\cite{bdd100k}, MatrixCity~\cite{matrixcity}, and UAVid~\cite{uavid}. We also construct a synthetic video dataset using the CARLA~\cite{carla} simulator.

Since BDD100K and UAVid provide ground-truth segmentation maps only for keyframes, we use SAM 3~\cite{Carion2025SAM3S} to obtain per-frame segmentation maps. MatrixCity does not provide segmentation maps, so we obtain them using SAM 3. We define a label set aligned with the semantic classes of our generated meshes, with an additional \emph{sky} class.

Since BDD100K and UAVid do not provide ground-truth depth maps, we estimate metric-scale depth maps for each frame using Depth Anything 3 GIANT-1.1-NESTED~\cite{depthanything3}. MatrixCity provides per-frame depth maps in metric-scale, and we use them. For CARLA~\cite{carla}, we render ground-truth depth and segmentation maps. All video clips consist of 81 frames at a resolution of $768\times432$.

\paragrapht{Training.}
We fine-tune Cosmos-Transfer2.5-2B~\cite{cosmostransfer25}, conditioning it on segmentation and depth maps through its two ControlNet~\cite{controlnet} branches.
The LoRA~\cite{lora} adapters are inserted into the attention and MLP layers of the diffusion transformer with a rank of $32$ and a scaling parameter of $\alpha=16$, and are trained with a learning rate of $10^{-4}$. In addition to the LoRA adapters, we fully fine-tune both ControlNet branches with a learning rate of $5\times10^{-5}$.
We use AdamW with a weight decay of $0.01$, a linear warmup of 200 iterations, and gradient clipping with a maximum norm of $1$.
To support inference with either condition, we drop only the segmentation map with probability $0.1$, only the depth map with probability $0.1$, and both maps with probability $0.05$. For classifier-free guidance~\cite{cfg}, we drop the caption with probability $0.1$.

\paragrapht{Inference.}
Given a camera trajectory, we first render the generated semantic mesh from the target viewpoints to obtain depth and segmentation maps. A pixel whose camera ray does not intersect any surface is labeled \emph{sky} if the ray points above the horizon. If the ray points below the horizon, the pixel is labeled \emph{unknown}, as the ray extends beyond the scene boundary. Pixels on faces labeled \emph{unknown} or \emph{empty} are also marked as \emph{unknown}. We use 35 denoising steps for sampling and apply classifier-free guidance~\cite{cfg} with a guidance scale of $3$.

\subsection{Evaluation Benchmark}
\label{sec:suppl-benchmark}
\begin{figure*}[t]
  \centering
  \includegraphics[width=\textwidth]{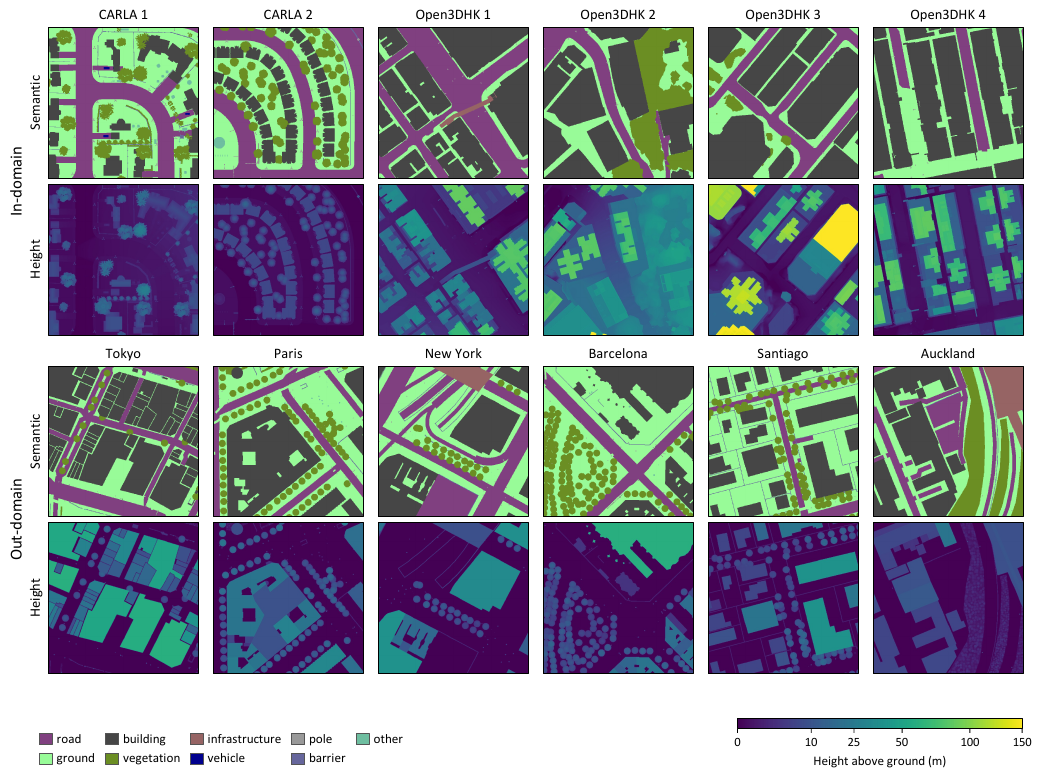}\vspace{-5pt}
  \caption{\textbf{Examples of the benchmark layouts.} Each column shows the semantic map (top) and the height map (bottom) of one $130{\times}130$\,m scene, from the \emph{In-domain} split (upper block) and the \emph{Out-domain} split (lower block). Heights are measured from the ground level of each scene.}
  \label{fig:suppl_benchmark}\vspace{-10pt}
\end{figure*}

Our benchmark consists of 33 scenes of $130{\times}130$\,m in two splits, shown in \cref{fig:suppl_benchmark}.

\subsubsection{In-domain Split}
The \emph{In-domain} split contains six CARLA scenes and seven Open3DHK scenes.
Their maps are obtained by ray casting as in the training data (\cref{sec:suppl-dataset}), and their ground-truth meshes are cut to the scene.

\subsubsection{Out-domain Split}
To evaluate generalizability of \ours, we construct the \emph{Out-domain} split containing 20 scenes of real cities built from OpenStreetMap (OSM)~\cite{osm}, which have no ground-truth meshes.

\paragrapht{Scene selection.}
We select one district from each of 20 cities over six continents, excluding Hong Kong and Helsinki, which appear in the training data.
The scenes come from Tokyo, Seoul, Bangkok, and Jerusalem in Asia, Paris, Amsterdam, Barcelona, and Warsaw in Europe, New York, Vancouver, Montreal, and Mexico City in North America, Santiago, Bogot\'a, and Porto Alegre in South America, Cape Town, Johannesburg, and Cairo in Africa, and Sydney and Auckland in Oceania.
Within each candidate district, we slide a $210{\times}210$\,m window and keep windows with $22$--$40\%$ building coverage, at least 20 buildings, and at least $6\%$ road coverage.
Among them, we choose the window with the most diverse small street objects, such as poles, traffic lights, traffic signs, street furniture, walls, fences, and trees, and crop its central $130{\times}130$\,m.

\paragrapht{Semantic maps.}
We rasterize the OSM data of October 2026 at the resolution of the training maps, about $10$\,cm per pixel, using the fixed tag table in \cref{tab:suppl_osm_tags}.
Lines and points are given a footprint.
Roads take their \texttt{width} tag, or the number of lanes times $3.3$\,m, or a default width per road type.
Trees become crown disks of their tagged crown diameter, $6$\,m by default, and poles, traffic lights, and traffic signs become small disks sized after their footprints in the training maps.
Since OSM often places traffic signals and signs on the road centerline, we move them to the curb.
Features hidden from above, such as tunnels and underground structures, are skipped, and where features overlap, the topmost surface is kept, following the training maps.
OSM does not map vehicles, so this split contains no vehicles.
\begin{table}[t]
  \centering
  \scriptsize
  \setlength{\tabcolsep}{3pt}
  \caption{\textbf{OSM tags used for the \emph{Out-domain} semantic maps.} Pixels covered by no listed feature are labeled ground.}
  \label{tab:suppl_osm_tags}
  \begin{tabular}{@{}l p{6.0cm}@{}}
    \toprule
    Class & OSM features \\
    \midrule
    Road           & \texttt{highway=*} carriageways, parking areas \\
    Ground         & footways, paths, and other \texttt{landuse} / \texttt{leisure} / \texttt{natural} areas \\
    Building       & \texttt{building=*} \\
    Vegetation     & \texttt{natural=tree} / \texttt{tree\_row} / \texttt{wood} / \texttt{scrub}, \texttt{landuse=forest}, \texttt{barrier=hedge} \\
    Water          & \texttt{natural=water}, \texttt{waterway=*} \\
    Infrastructure & \texttt{bridge=*}, \texttt{man\_made=bridge}, motorways with \texttt{layer}${}\geq1$, \texttt{railway=*} except trams \\
    Pole           & \texttt{highway=street\_lamp} / \texttt{traffic\_signals} / \texttt{stop} / \texttt{give\_way}, \texttt{traffic\_sign=*}, \texttt{power=pole}, utility poles \\
    Barrier        & \texttt{barrier=wall} / \texttt{fence} / \texttt{guard\_rail} \\
    Other          & benches, waste baskets, bicycle parking, bollards, shelters, and similar amenities \\
    \bottomrule
  \end{tabular}\vspace{-5pt}
\end{table}

\paragrapht{Heights.}
We assume flat terrain and place ground-level classes such as roads and water at ground level.
Every other object takes its height from the OSM height or floor-count tags when available, although the tag coverage varies widely across cities.
For the untagged objects, we ask an LLM~\cite{openai2026gpt6sol} for one city-aware height per object, calibrated on the tagged buildings nearby.
Since a single height per tree group would make every canopy a flat plateau, we instead ask the LLM for the typical height range of each tree type and draw the height of every tree crown from that range.
All LLM answers are generated once and fixed as part of the benchmark.

\subsubsection{Input Resolution}
The native maps of each scene have $1331{\times}1331$ pixels, about $10$\,cm per pixel.
The baselines receive each scene as $512{\times}512$ maps, about $25$\,cm per pixel.
Plain downsampling breaks thin objects such as poles and fences into disconnected pieces, so we first downsample each class map with a Lanczos filter and take the class with the largest response, and then complete the thin classes.
A $512$ pixel takes a thin class when a thin object inside it reaches within $5$\,cm of the height at its center, and its height is raised to the top of that object.
\ours{} receives the same $512{\times}512$ maps upsampled back to the native resolution with the same per-class filter.
All methods therefore receive the same semantic layout information.

\subsection{Evaluation Protocols}
\label{sec:suppl-protocols}
The protocol for the geometric realism evaluation of the generated geometry is described with its results in \cref{sec:suppl-geometry}.

\subsubsection{Input configuration}
\label{sec:suppl-inputs}
\begin{table}[t]
  \centering
  \scriptsize
  \setlength{\tabcolsep}{4pt}
  \caption{\textbf{Mapping of our classes to the input classes of MajutsuCity~\protect\cite{majutsucity}.}}
  \label{tab:suppl_majutsu_labels}
  \begin{tabular}{@{}l p{5.6cm}@{}}
    \toprule
    MajutsuCity & Our classes \\
    \midrule
    Road       & Road, Infrastructure, Vehicle \\
    Ground     & Ground, Pole, Barrier, Other \\
    Building   & Building \\
    Vegetation & Vegetation \\
    Water      & Water \\
    \bottomrule
  \end{tabular}\vspace{-5pt}
\end{table}
All methods receive the same benchmark layouts (\cref{sec:suppl-benchmark}), adapted only to the input format of each baseline. For a fair geometry comparison, each baseline is compared with \ours{} generated from the same semantic information.

Map2World~\cite{map2world} receives our semantic map unchanged, with each class as one region.
Since it describes each region with a text prompt, we write one prompt per class from its label in the style of Map2World, such as ``Buildings in the Paris streetscape'', and it is compared with \ours{} generated from the same full map. For fair comparison, \ours builds text prompt of each clip using per-class prompts used by Map2World, by concatenating prompts of five map regions nearest to the camera.

MajutsuCity~\cite{majutsucity} supports only five of our classes and conditions only on building heights.
It therefore receives the semantic map reduced to these classes (\cref{tab:suppl_majutsu_labels}) together with the building heights of our height map, and it is compared with \ours{} generated from the same reduced map.

MajutsuCity~\cite{majutsucity} sets the heights of trees and street lamps and the spacing between them in layout pixels, which assumes about $1$\,m per pixel.
At the $25$\,cm pixels of our maps, its trees would therefore be only about $1.4$--$2.8$\,m tall.
For a fair comparison, we scale the tree and lamp heights and their spacing by $3.94$, the ratio of the two pixel sizes, which gives trees of about $7$--$9$\,m and lamps of $5.5$\,m.
The buildings are not affected, so the building height MAE is unchanged, and we use this rescaled version in all geometry comparisons (\cref{tab:layout_main}, \cref{fig:qual_mesh}, and \cref{fig:suppl_qual_mesh}).
All meshes are compared without textures.

\subsubsection{Pairwise Geometry Evaluation}
\label{sec:suppl-pairwise}
GPT~\cite{gpt5.6} evaluation compares the results of two methods on the same scene with rendered views.

\paragrapht{Rendered views.}
\begin{figure*}[t]
  \centering
  \includegraphics[width=\textwidth]{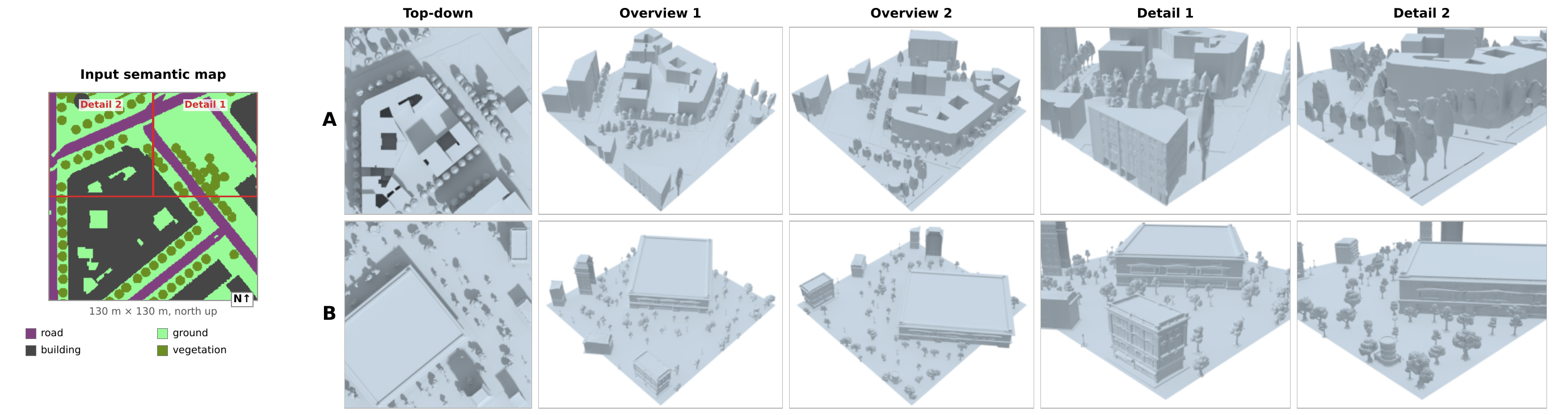}\vspace{-5pt}
  \caption{\textbf{Rendered views of one pair in the pairwise evaluation.} For an \emph{Out-domain} scene in Paris, the two results A and B are shown in the same five views, a top-down view, two overview views of the whole scene, and two detail views of the quarters marked on the input semantic map (left).}
  \label{fig:suppl_study_views}\vspace{-10pt}
\end{figure*}
We render each mesh as untextured clay from five views, using the same cameras for the two results of a pair (\cref{fig:suppl_study_views}).
The views are an orthographic top-down view of the whole scene, two whole-scene oblique views from the northeast and northwest at an elevation of $45^\circ$, and two detail views of the northeast and northwest quarters at an elevation of $25^\circ$.
For the Open3DHK~\cite{open3dhk} scenes, whose tall buildings would fill a low close-up, the two detail views are instead the oblique views of the whole scene magnified by $1.6\times$.
The judge sees the semantic map of the scene with its class legend.

\paragrapht{Criteria.}
The two results, labeled A and B, are judged on three criteria:
\begin{itemize}
  \item \textbf{Spatial alignment}: whether built-up and open areas match the map in position, footprint, and extent, and whether buildings, vegetation, and street objects stay within their mapped regions.
  \item \textbf{Semantic correctness}: whether each mapped region is filled with the right kind of object, and whether each object reads as one object of its category.
  \item \textbf{Structural coherence}: whether buildings, roads, ground, and open spaces connect into one continuous block structure.
\end{itemize}
The judge is asked to ignore building heights, which the semantic map does not specify, and to answer A, B, or tie for each criterion independently.

\paragrapht{GPT judge.}
\paragrapht{GPT judge.}
\begin{figure*}[t]
  \centering
  \fbox{\parbox{0.97\textwidth}{\scriptsize
  \textbf{System.}
  You are an expert in 3D urban scene modelling. You look at generated city blocks the way an urban designer or a game environment artist would: whether each scene follows the given map, and whether it reads as a convincing, usable city block. You are shown two untextured 3D scenes, A and B, generated by two different methods from the same input semantic map, and you compare them on three criteria. Judge only from the given images and answer only in the requested JSON format.\\[4pt]
  \textbf{User.}
  Input (11 images, in this order):\\
  1. Image 1: the input semantic map of a 130 m x 130 m area, north up. Colour $\rightarrow$ category:\\
  \hspace*{1.2em}\texttt{\{CLASS\_LEGEND\}}\\
  2. Images 2-6: Result A. Images 7-11: Result B. Both are rendered from the meshes using the same cameras:\\
  \hspace*{1.2em}- Images 2 and 7: top-down orthographic view, aligned with the map (shadows on to show relief).\\
  \hspace*{1.2em}- Images 3 and 8: whole-scene oblique view from the north-east, 45 degrees above the ground, framed so that the entire scene, including the tallest buildings, is in view; the north-east corner is at the bottom of the image.\\
  \hspace*{1.2em}- Images 4 and 9: the same whole-scene view from the north-west; the north-west corner is at the bottom.\\
  \hspace*{1.2em}- Images 5 and 10: \texttt{\{VIEW\_NE\}}\\
  \hspace*{1.2em}- Images 6 and 11: \texttt{\{VIEW\_NW\}}\\
  Use the whole-scene views (images 3-4 and 8-9) to see the overall composition of each scene, and the other oblique views (images 5-6 and 10-11) to see details.
  Both results are untextured geometry in one uniform colour; do not judge colour, texture or lighting.\\[4pt]
  Spatial Alignment: Are things placed where the map puts them?\\
  \hspace*{1.2em}- Do the built-up and open areas match the map in position, footprint and extent?\\
  \hspace*{1.2em}- Do buildings, vegetation and street objects stay within their mapped regions, leaving roads and open ground open?\\[2pt]
  Semantic Correctness: Is each mapped region filled with the right kind of object?\\
  \hspace*{1.2em}- Is there a building where the map shows a building, vegetation where it shows vegetation, and poles, lights and signs where those are mapped?\\
  \hspace*{1.2em}- Does each object read as one object of its category, rather than as another category or a mix of categories?\\[2pt]
  Structural Coherence\\
  \hspace*{1.2em}- Do the parts of the scene fit together into one connected city block?\\
  \hspace*{1.2em}- Do buildings, roads, ground and open spaces connect into a continuous block structure (streets, parcels, building rows)\\[4pt]
  For all three, ignore building height: the map has no height information, so any building height is acceptable.\\[2pt]
  Judging: for each criterion, decide which result, A or B, meets it better, or answer Tie if neither is better. A and B are in random order; judge the three criteria independently.\\[2pt]
  Output only this JSON, with the result for each criterion:\\
  \texttt{\{"spatial\_alignment": \{"winner": "A", "B" or "Tie"\},}\\
  \texttt{\phantom{\{}"semantic\_correctness": \{"winner": "A", "B" or "Tie"\},}\\
  \texttt{\phantom{\{}"structural\_coherence": \{"winner": "A", "B" or "Tie"\}\}}
  }}\vspace{-5pt}
  \caption{
    \textbf{Prompt of the GPT judge.}
    The system and user messages are sent together with the 11 images.
    \texttt{\{CLASS\_LEGEND\}} is replaced by the colour-to-category mapping of the classes appearing in each input semantic map.
    \texttt{\{VIEW\_NE\}} and \texttt{\{VIEW\_NW\}} are replaced by descriptions of the north-east and north-west quarter-scene close-ups, respectively, or of the corresponding magnified whole-scene oblique views for Open3DHK~\cite{open3dhk} scenes.
  }
  \label{fig:suppl_gpt_prompt}\vspace{-10pt}
\end{figure*}
We use GPT~\cite{gpt5.6} through its API with a medium reasoning effort and a fixed output schema, and each call receives the semantic map and the five views of the two results, with the prompt in \cref{fig:suppl_gpt_prompt}.
Each scene is judged once per run with a single A/B order, which is drawn at random per scene, balanced so that \ours{} appears as A in about half of the scenes, and kept the same across the three runs.
We repeat the evaluation three times and report the mean and standard deviation of the win rates.

\paragrapht{Effect of \textit{\ourscond{}}.}
Unlike the scene-level comparison in \cref{tab:layout_main}, the ablation in \cref{tab:abl_voxsem_gpt} is evaluated on smaller columns.
\ours{} and the variants without voxel semantics and the other conditioned on lifted layouts generate the shape \slat{} on the same generated sparse structures.
Since this comparison concerns local geometry, we evaluate it on 150 non-overlapping $50{\times}50$\,m columns, 75 for the \emph{In-domain} split (20 from CARLA~\cite{carla} and 55 from Open3DHK~\cite{open3dhk}) and 75 for the \emph{Out-domain} split.
A $130{\times}130$\,m scene holds at most four non-overlapping columns, so to obtain more samples, we crop the columns from slightly larger regions centered on the benchmark scenes, taken from the same source data.
We render the five views with the cameras scaled to the column, change the area in the prompt to $50{\times}50$\,m, and rank three variants with GPT~\cite{gpt5.6}. Since we have three models, we use mean ranking instead of win rates. For this ablation, we adapt the pairwise prompt in Fig.~\ref{fig:suppl_gpt_prompt} to include the five rendered views of all three variants and ask GPT to rank them from first to third for each criterion.

\subsubsection{Other Geometry Metrics}

\paragrapht{Building height MAE.}
We measure how closely the generated buildings follow the input heights on a $512{\times}512$ grid over each scene.
We rasterize the top surface of the generated mesh from above and compare it with the input height map on the building pixels of the input semantic map.
Both heights are measured from their own ground level, the median over road and ground pixels, so that a global vertical offset is not counted.
Each method is compared with the height map it received, and we average the absolute error over the building pixels of each scene and then over the scenes.
Map2World~\cite{map2world} receives no height input, so height MAE is reported only for MajutsuCity~\cite{majutsucity}.

\subsubsection{Appearance Evaluation}
\label{sec:suppl-appearance-eval}
\paragrapht{Camera trajectories.}
For each benchmark scene, we draw two street-level and two aerial camera trajectories, which gives 132 clips in total.
Street-level cameras move at an eye height of $1.8$\,m, and aerial cameras move about $25$\,m above the ground and look down on the scene.
We adjust the viewing angles of each trajectory so that the camera rarely looks past the edge of the scene.
Each clip has 81 frames at $768{\times}432$ with a horizontal field of view of $90^\circ$.
\ours{} generates each clip from the depth and semantic maps rendered from its generated mesh, and the outputs of the baselines are rendered along the same trajectories at the same resolution.

\paragrapht{Appearance baselines.}
We evaluate the end-to-end appearance quality of layout-conditioned methods. 
Each baseline runs with its official code and weights on the same benchmark, with our inputs converted only to its input format, while \ours{} generates every clip from the mesh it builds from the full semantic map.
All clips are $768{\times}432$; CityDreamer and MeSS are rendered at a slightly higher resolution and downscaled.

CityDreamer~\cite{citydreamer} and GaussianCity~\cite{gaussiancity} take a semantic map in their own classes and a height field.
We map road and infrastructure to their road class, building to building, vegetation to green land, water to coast, and all other classes to their generic zone class.
Following their training data, roads and green lands receive constant heights of 4\,m and 13\,m, and buildings take our heights above the local ground with a minimum of 5\,m.
The maps are resampled to their pixel size of about $0.45$\,m and centered in their $2048{\times}2048$ canvas, padded with the zone class.
Since their world is stretched horizontally relative to ours, each camera is placed at the same map position and height above the road surface, and is turned to look at the same target point.

UrbanWorld~\cite{urbanworld} takes OpenStreetMap data, so we convert our maps into an OSM file, where roads become centerlines typed by their width, buildings become footprints with a flat roof height, vegetation becomes wood or grass depending on its height, water becomes water, and the remaining classes become pedestrian areas.
We run its official pipeline, restore its official color correction, which is lost when the textured scene is exported, and render the scene with Blender Cycles.

MeSS~\cite{mess} textures a given semantic mesh.
Since the \emph{Out-domain} split has no ground-truth mesh, we give MeSS the semantic mesh generated by \ours{} for every scene, with our classes mapped to its material categories, so that it shares our geometry and differs only in appearance.

Map2World~\cite{map2world} and MajutsuCity~\cite{majutsucity} generate textured meshes from the inputs in \cref{sec:suppl-inputs}.
For Map2World, we export the textured mesh with its own texture baking, scale it to metric units, and render it with Blender Cycles under fixed lighting.
For MajutsuCity, we rescale its tree and street lamp assets to the metric scale of our scenes and render the scene file it produces with its own sky, lighting, and color management, replacing only the camera.

\paragrapht{Metrics.}
We compute CLIP-IQA~\cite{clipiqa} with the official zero-shot model on each $768{\times}432$ frame without resizing, and average it over all frames.
For FID~\cite{fid}, we use the clean-fid implementation with all 10,692 frames of each method (132 clips of 81 frames) and a reference set of 25,000 images drawn at random from Mapillary Vistas~\cite{neuhold2017mapillary}, resized and center-cropped to $768{\times}432$.

\section{Additional Experimental Results}

\label{sec:suppl-results}
\subsection{Layout-Conditioned Mesh Generation}
\label{sec:suppl-layout}

\subsubsection{Geometric Realism Evaluation}
\label{sec:suppl-geometry}
\paragrapht{Protocol.}
We evaluate the geometric realism of \ours{} against a layout extrusion baseline.
Both methods use the same semantic and height maps: \ours{} generates complete scenes through its full pipeline, while layout extrusion constructs meshes by extruding the input height map.
Specifically, each pixel forms a flat top at its height, with vertical walls connecting neighboring pixels at different heights.

Following~\cite{achlioptas18a,pointflow,blockfusion,worldgrow}, we adopt three metrics to assess geometric realism:
\begin{itemize}
  \item \textbf{MMD} (minimum matching distance) measures the average distance from each reference sample to its nearest generated sample, reflecting fidelity to the reference distribution.
  \item \textbf{COV} (coverage) measures the fraction of reference samples selected as the nearest neighbor of at least one generated sample, reflecting diversity.
  \item \textbf{1-NNA} measures the balanced accuracy of a leave-one-out nearest-neighbor classifier distinguishing generated and reference samples, with 50\% indicating indistinguishable distributions.
\end{itemize}

To capture fine-grained geometric details, we partition each of the 13 \emph{In-domain} benchmark scenes into $10{\times}10$\,m subcolumns spanning the full scene height, yielding 1,768 subcolumns.
For the reference distribution, we sample approximately 3,725 subcolumns from the validation split.
Since each generated subcolumn can cover at most one reference subcolumn, COV is bounded by about 47\%, the ratio of the two set sizes.
Each subcolumn is represented by 2,048 uniformly sampled surface points, with pairwise distances computed using Chamfer distance (CD) and Earth Mover's distance (EMD).
We repeat the evaluation over 20 random draws of the reference set and report the average results.
For 1-NNA, we exclude spatially nearby subcolumns from neighbor searches to reduce spatial correlation.
\begin{table}[h]
  \centering
  \footnotesize
  \setlength{\tabcolsep}{3pt}
  \caption{\textbf{Geometric realism evaluation.}
  Comparison of generated geometry using MMD, COV, and 1-NNA under Chamfer distance (CD) and Earth Mover's distance (EMD).
  MMD is reported in meters, and COV and 1-NNA in \%.
  Results are averaged over 20 trials.}
  \label{tab:geometry_distribution}
  \resizebox{\columnwidth}{!}{%
  \begin{tabular}{@{}l ccc ccc@{}}
    \toprule
    & \multicolumn{3}{c}{CD} & \multicolumn{3}{c}{EMD} \\
    \cmidrule(lr){2-4} \cmidrule(l){5-7}
    Method & MMD\,$\downarrow$ & COV\,$\uparrow$ & 1-NNA\,$\downarrow$ & MMD\,$\downarrow$ & COV\,$\uparrow$ & 1-NNA\,$\downarrow$ \\
    \midrule
    Layout extrusion & 1.019 & 25.0 & 71.6 & 2.800 & 25.1 & 74.0 \\
    \ours{}              & \textbf{0.901} & \textbf{26.9} & \textbf{61.6} & \textbf{2.550} & \textbf{28.0} & \textbf{61.3} \\
    \bottomrule
  \end{tabular}%
  }
\end{table}

\paragrapht{Results.}
As shown in \cref{tab:geometry_distribution}, \ours{} outperforms layout extrusion on all metrics
under both CD and EMD. \ours{} reduces MMD from 1.019\,m to 0.901\,m with CD and from 2.800\,m to 2.550\,m with EMD, improves COV by 1.9 and 2.9 percentage points, and reduces 1-NNA from 71.6\% to 61.6\% and from 74.0\% to 61.3\%, respectively.
Since the extrusion already reproduces the top surfaces of the layout exactly, these gains mainly reflect the geometry beyond the top-down layout, such as facades, overhangs, and tree canopies, indicating that \ours{} generates more realistic 3D geometry from the same layout.

\subsubsection{Qualitative Comparison}
\label{sec:suppl-qualitative}
\begin{figure*}[t]
  \centering
  \includegraphics[width=\textwidth]{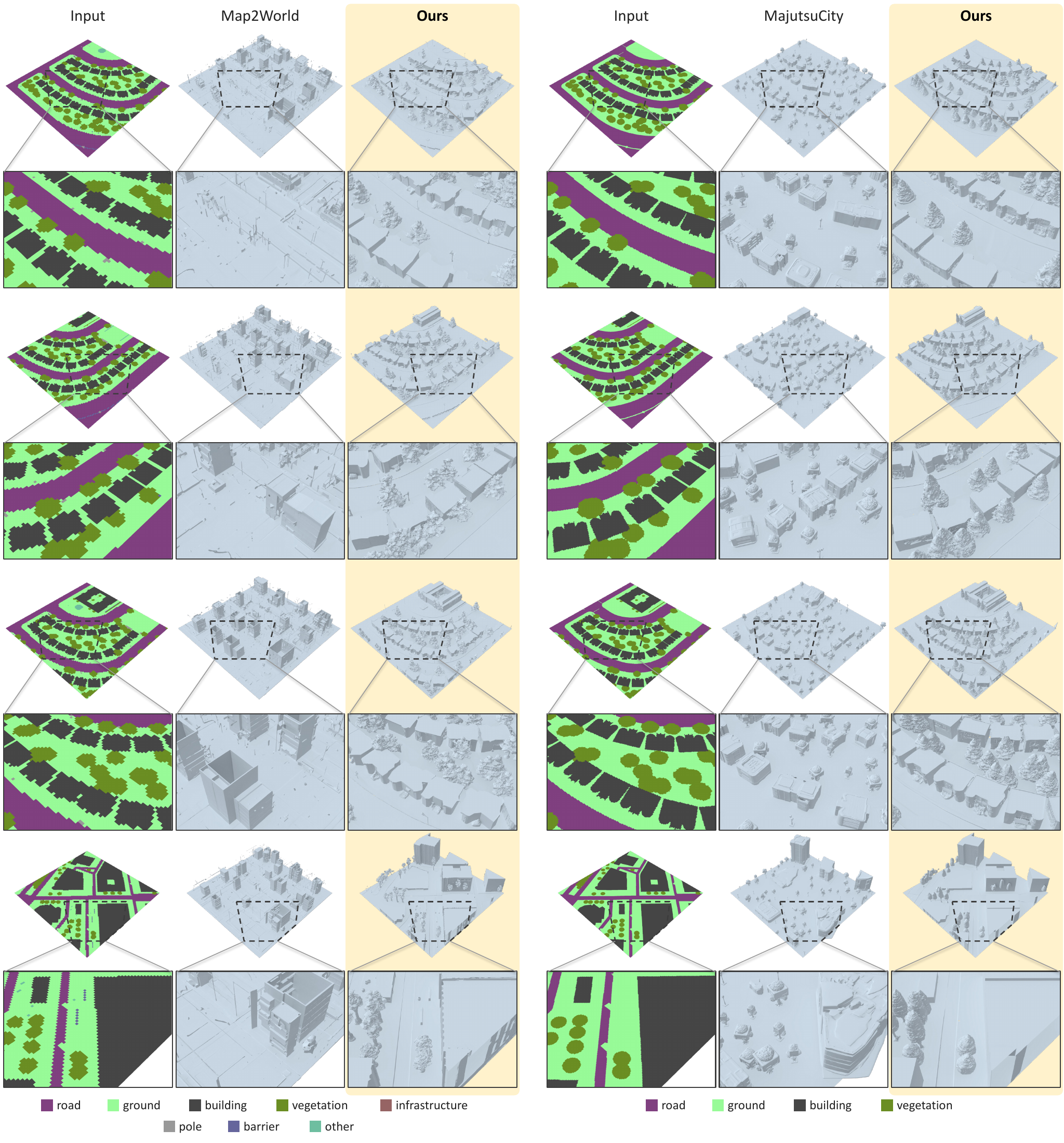}\vspace{-5pt}
  \caption{\textbf{Additional qualitative comparison of layout-conditioned geometry generation.} For each scene, we show the input layout and the untextured meshes with a close-up of the dashed region, compared with Map2World~\protect\cite{map2world} (left) and MajutsuCity~\protect\cite{majutsucity} (right). MajutsuCity supports only road, ground, building, vegetation, and water among our classes, so it receives the layout reduced to these five classes (\cref{tab:suppl_majutsu_labels}). \ours{} follows the footprints and heights in the layout and generates detailed geometry.}
  \label{fig:suppl_qual_mesh}\vspace{-10pt}
\end{figure*}

\cref{fig:suppl_qual_mesh} shows additional comparisons with Map2World~\cite{map2world} and MajutsuCity~\cite{majutsucity}, extending \cref{fig:qual_mesh}.
Each scene is shown as an untextured mesh, together with a close-up of the dashed region.
Map2World often produces fragmented, wall-like pieces that do not follow the building footprints.
MajutsuCity places buildings and trees in the given regions, but their shapes and heights often differ from the layout, and its trees are sparser than the canopies in the layout.
\ours{} follows the footprints and heights of the buildings and fills each vegetation region with tree canopies.
It also generates small structures given in the layout, such as the low fence in the left side of last scene.

\begin{figure*}[t]
  \centering
  \includegraphics[width=\textwidth]{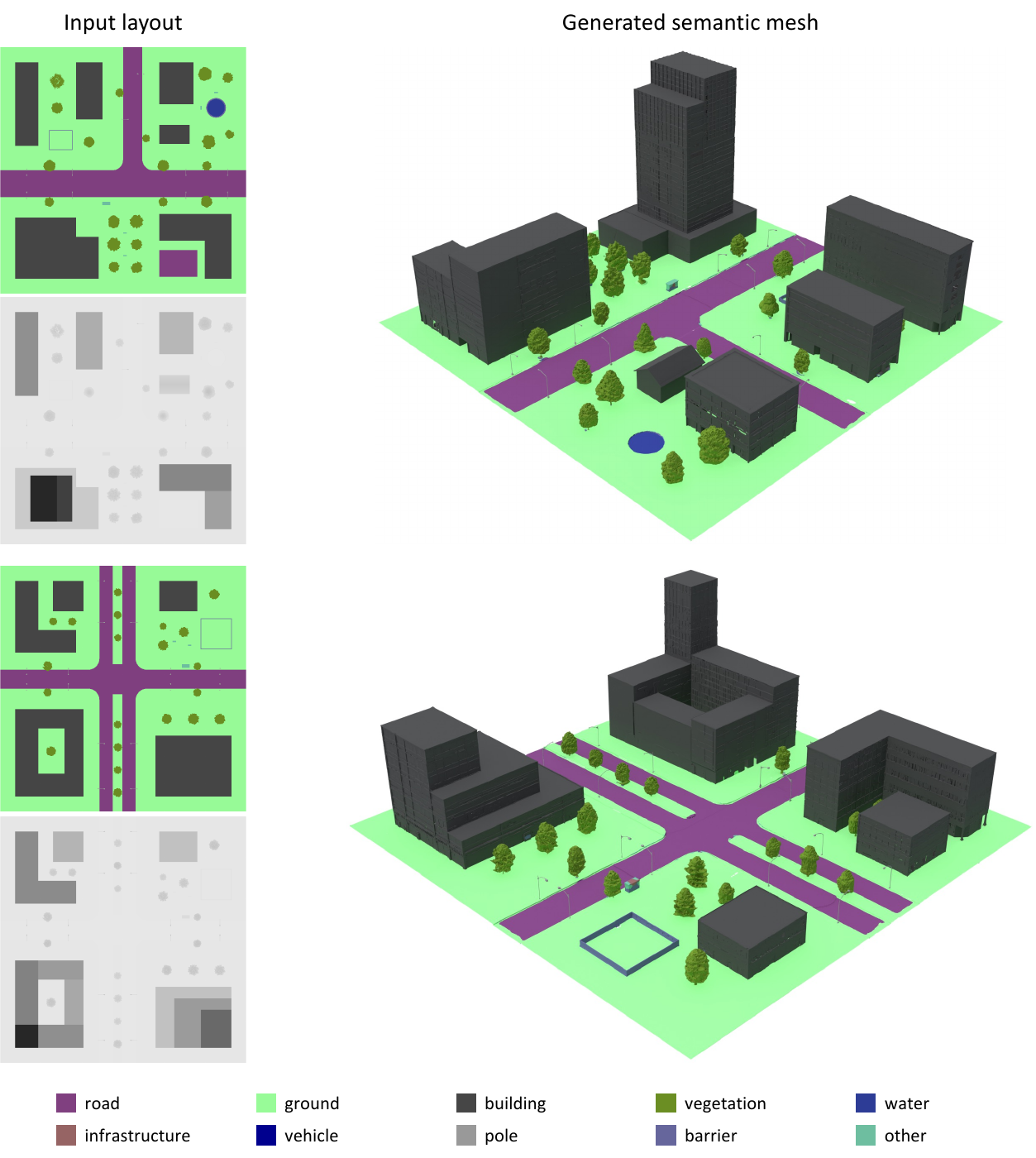}\vspace{-5pt}
  \caption{\textbf{Semantic meshes generated by \ours{}.} For each scene, we show the input layout (semantic map, top, and height map, bottom) and the generated mesh colored by its face semantics.}
  \label{fig:suppl_semmesh1}\vspace{-10pt}
\end{figure*}

\subsection{Appearance Generation}
\label{sec:suppl-appearance-results}
\subsubsection{Qualitative Comparison}
\label{sec:suppl-appearance-qual}
\begin{figure*}[t]
  \centering
  \includegraphics[width=\textwidth]{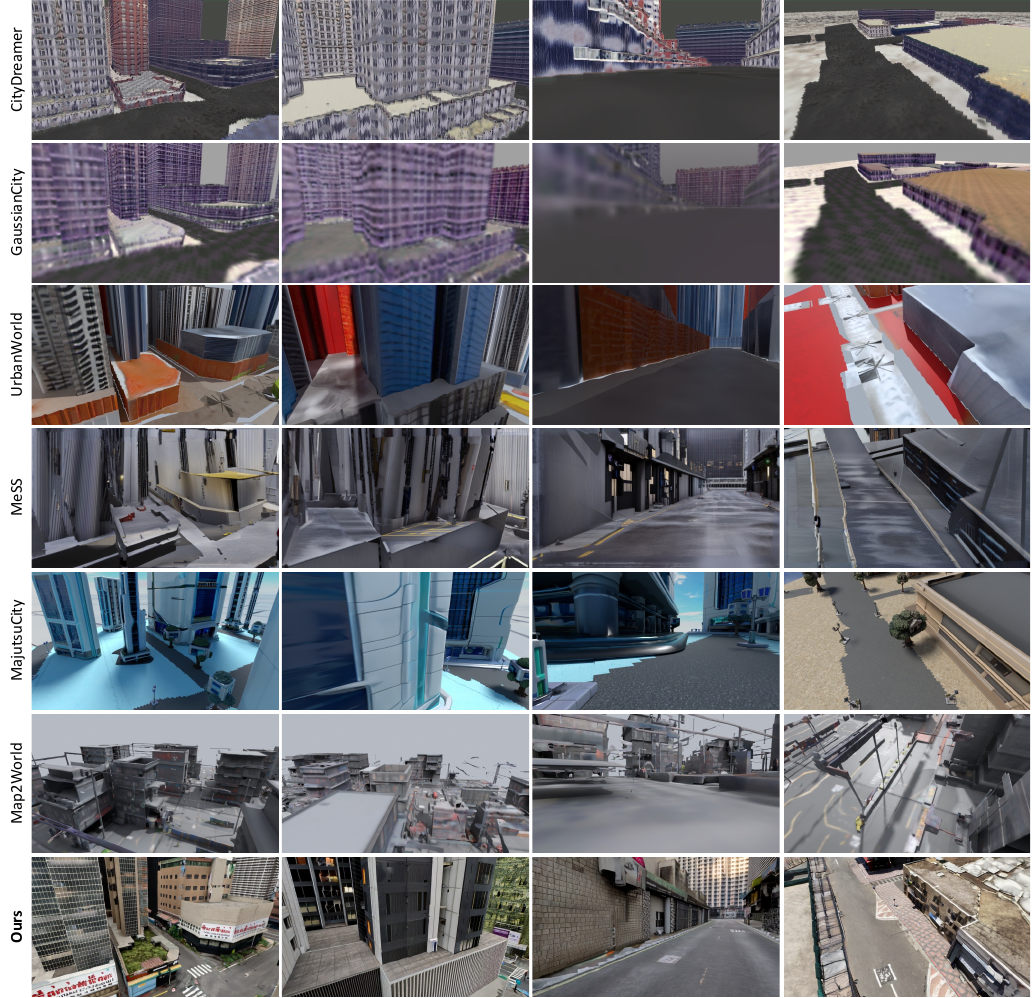}\vspace{-5pt}
  \caption{\textbf{Additional qualitative comparison of appearance.} Frames at the same camera pose for all methods, on three In-domain Open3DHK scenes and an Out-domain OSM scene of Cape Town that are not shown in \cref{fig:main_appearance}. The baselines show blurred or repeated facade textures, flat colors, or missing backgrounds, while our frames keep realistic materials and small details such as signs and road markings.}
  \label{fig:suppl_video_qual}\vspace{-10pt}
\end{figure*}
\cref{fig:suppl_video_qual} shows additional comparisons of appearance with the baselines in \cref{tab:appearance_quality}, extending \cref{fig:main_appearance}.
For each scene, the frames of all methods are taken from the same camera trajectory (\cref{sec:suppl-appearance-eval}).
Compared to the baselines, \ours{} produces more realistic materials, coherent facade textures, and finer details such as signs and road markings.
The appearance is guided by semantic and depth maps rendered from the generated mesh (\cref{sec:suppl-appearance}), maintaining consistency with the underlying geometry and face semantics.

\subsubsection{Text-Controlled Appearance}
\label{sec:suppl-textcontrol}
\begin{figure*}[t]
  \centering
  \includegraphics[width=\textwidth]{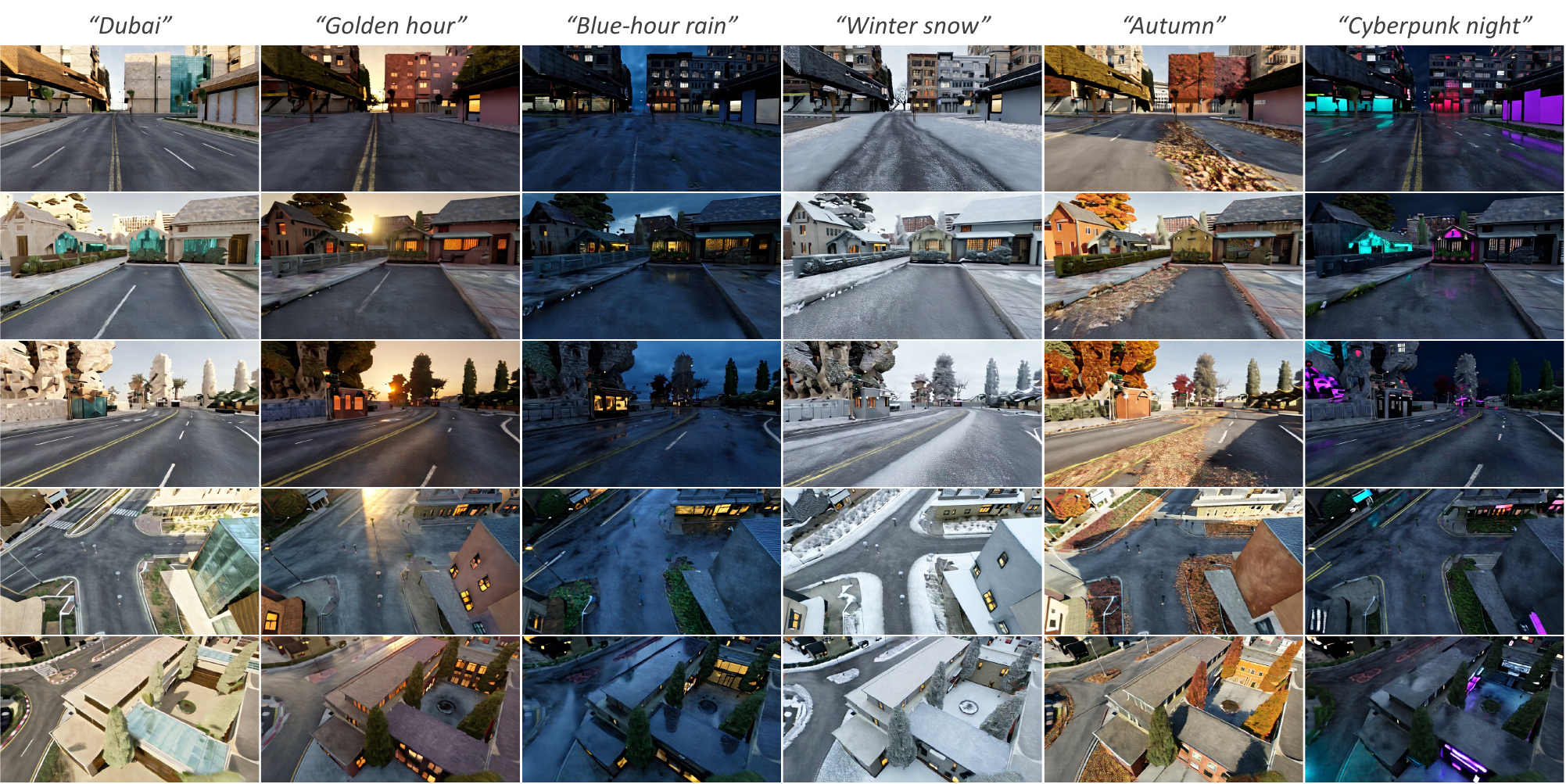}
  \caption{\textbf{Text-controlled appearance of the same generated scene.} Each appearance is generated along the same trajectory from the depth and semantic maps rendered from the same generated mesh and only the text prompt differs.}
  \label{fig:suppl_text_control}\vspace{-10pt}
\end{figure*}
Since our appearance generation takes a text prompt in addition to the depth and semantic maps rendered from the generated semantic mesh, the same semantic mesh can be rendered in different styles by changing only the text.
\cref{fig:suppl_text_control} shows appearances generated along the same camera trajectory using different text prompts, ranging from realistic settings, such as a Dubai cityscape and a golden-hour sunset, to imaginative settings, such as a cyberpunk night.
The road layout, building masses, vegetation, and camera motion follow the semantic mesh in all cases, while the materials, lighting, and atmosphere follow the text.
A single generated scene can thus be turned into diverse environments, for example, to simulate different conditions for the same urban layout.

\subsection{Ablation Studies}
\label{sec:suppl-ablation}

\subsubsection{\ourscond{}}
\label{sec:suppl-abl-voxsem}
\begin{figure*}[t]
  \centering
  \includegraphics[width=\textwidth]{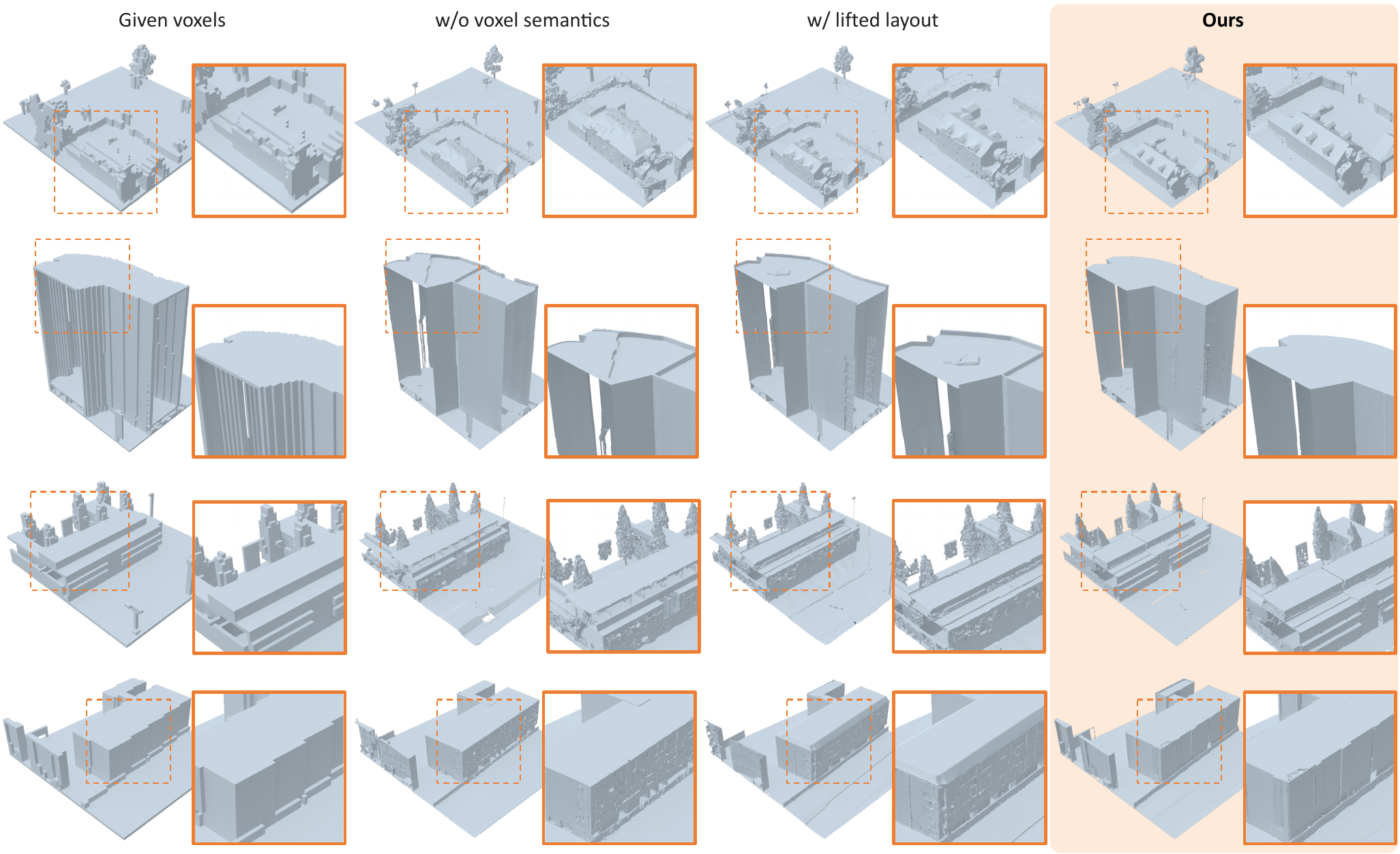}\vspace{-5pt}
  \caption{\textbf{Additional examples of the effect of
\textit{\ourscond{}}.}
Given the same sparse structure (left), the variant
without semantic conditioning produces ambiguous
or irregular geometry.
Direct conditioning on the lifted layout partially
alleviates these issues but lacks fine-grained 3D
semantic information.
In contrast, \ours{} leverages decoded voxel semantics
to generate class-appropriate geometry, as highlighted
in the zoomed-in views.}
  \label{fig:suppl_vox_sem_abl}\vspace{-10pt}
\end{figure*}

\cref{fig:suppl_vox_sem_abl} shows additional examples of \cref{fig:vox_sem_abl}.
Given the same sparse structure, the variants without voxel semantics or conditioned directly on the lifted layout often produce fragmented or irregular geometry.
In contrast, \ours{} leverages decoded voxel semantics as fine semantic conditioning to generate detailed structures such as clean roofs and facades, as highlighted in the zoomed-in views.

\subsubsection{Semantic Guidance for Appearance}
\label{sec:suppl-abl-semguide}
\begin{figure*}[t]
  \centering
  \includegraphics[width=\textwidth]{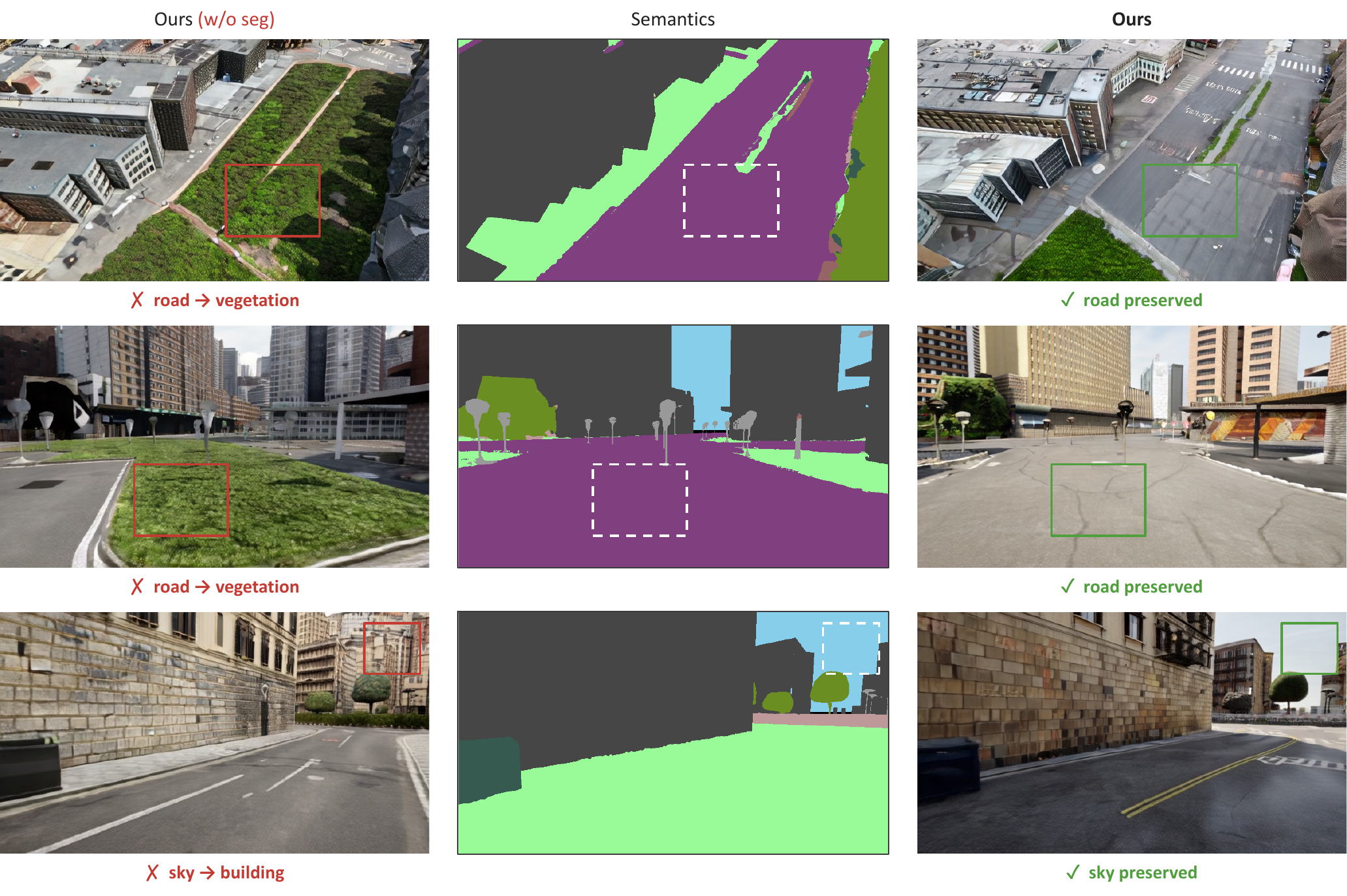}\vspace{-5pt}
  \caption{\textbf{Additional examples of the effect of semantic guidance for appearance.} For each frame, we show the result of the variant guided by depth only (left), the semantic map rendered from our generated mesh (middle), and the result of \ours{} guided by both depth and semantics (right). Without semantic guidance, flat road surfaces turn into vegetation and an open sky turns into a building, as marked by the boxes, whereas \ours{} preserves the classes given by the semantic map.}
  \label{fig:suppl_seg_ablation}\vspace{-10pt}
\end{figure*}

The variant without semantic guidance in \cref{tab:abl_semantic_guidance} uses the same fine-tuned model as \ours{}, but without semantic conditioning during sampling.
\cref{fig:suppl_seg_ablation} presents additional qualitative comparisons extending \cref{fig:seg_ablation}.
With depth guidance alone, the video model may generate appearances that differ from the intended surface semantics, such as grass on roads or building facades appearing in the sky.
Semantic guidance from the generated mesh helps align the synthesized appearance with the specified surface classes.

 \section{Downstream Applications}
\label{sec:suppl-application}

\paragrapht{Driving simulation.}
\begin{figure*}[t]
  \centering
  \includegraphics[width=\textwidth]{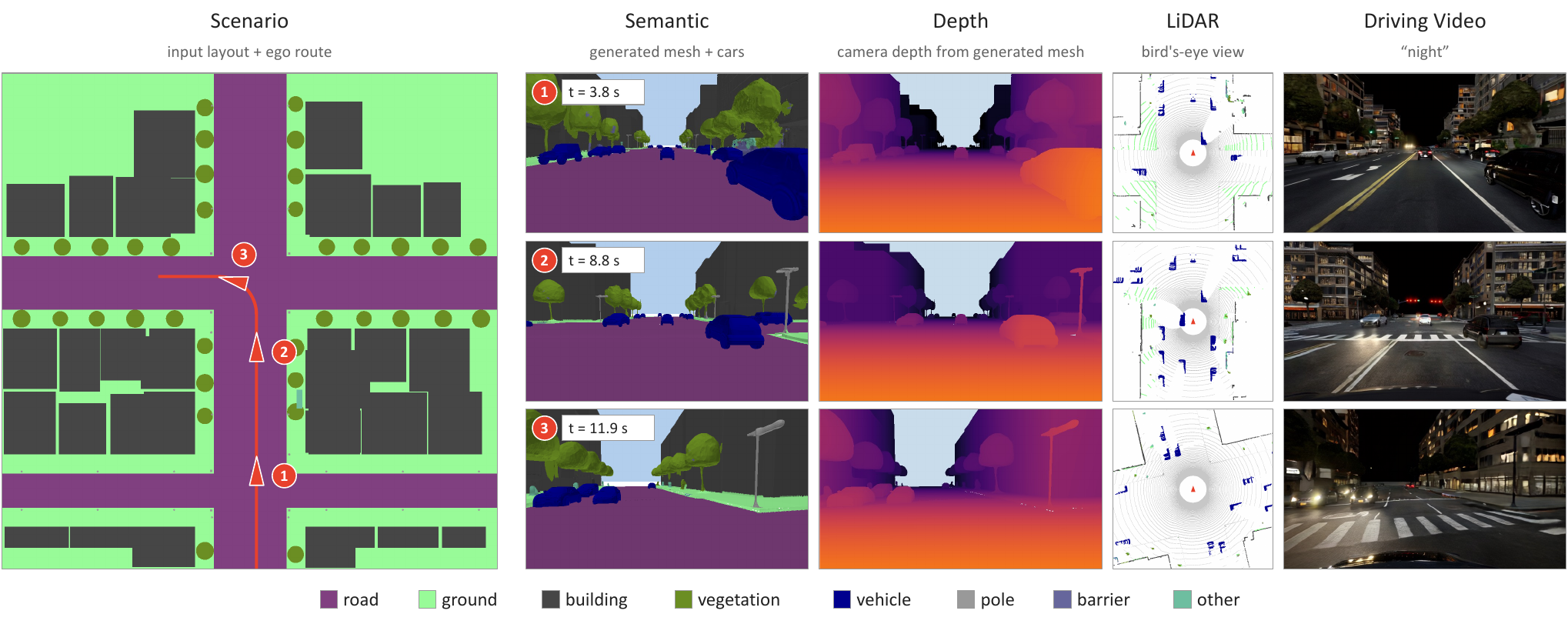}\vspace{-5pt}
  \caption{\textbf{Driving simulation using generated semantic meshes.}
We generate a semantic urban mesh from a user-defined intersection layout and construct a driving scenario with surrounding vehicles.
The generated mesh enables synchronized rendering of semantic maps, depth maps, and LiDAR scans, while the semantic and depth maps guide appearance synthesis under different weather and lighting conditions.}
  \label{fig:suppl_driving_sim}\vspace{-10pt}
\end{figure*}
The generated semantic meshes can also serve as 3D environments for driving simulation, allowing both urban layouts and driving scenarios to be customized.
As shown in \cref{fig:suppl_driving_sim}, we design a $130$\,m layout containing a signalized intersection and generate its semantic mesh using \ours{}.
We then populate the scene with vehicles from CARLA~\cite{carla} and define a driving scenario in which the ego vehicle approaches the intersection and makes a left turn.
Along the trajectory, we render semantic and depth maps and simulate semantic LiDAR scans, producing synchronized multimodal sensor data.
The rendered maps further guide our appearance generation (\cref{sec:suppl-appearance}) to synthesize the driving video.
This demonstrates how our method enables the creation of diverse driving environments and aligned camera, semantic, depth, and LiDAR data from user-defined layouts and scenarios.

\paragrapht{Urban analysis.}
\begin{figure*}[h]
  \centering
  \includegraphics[width=\textwidth]{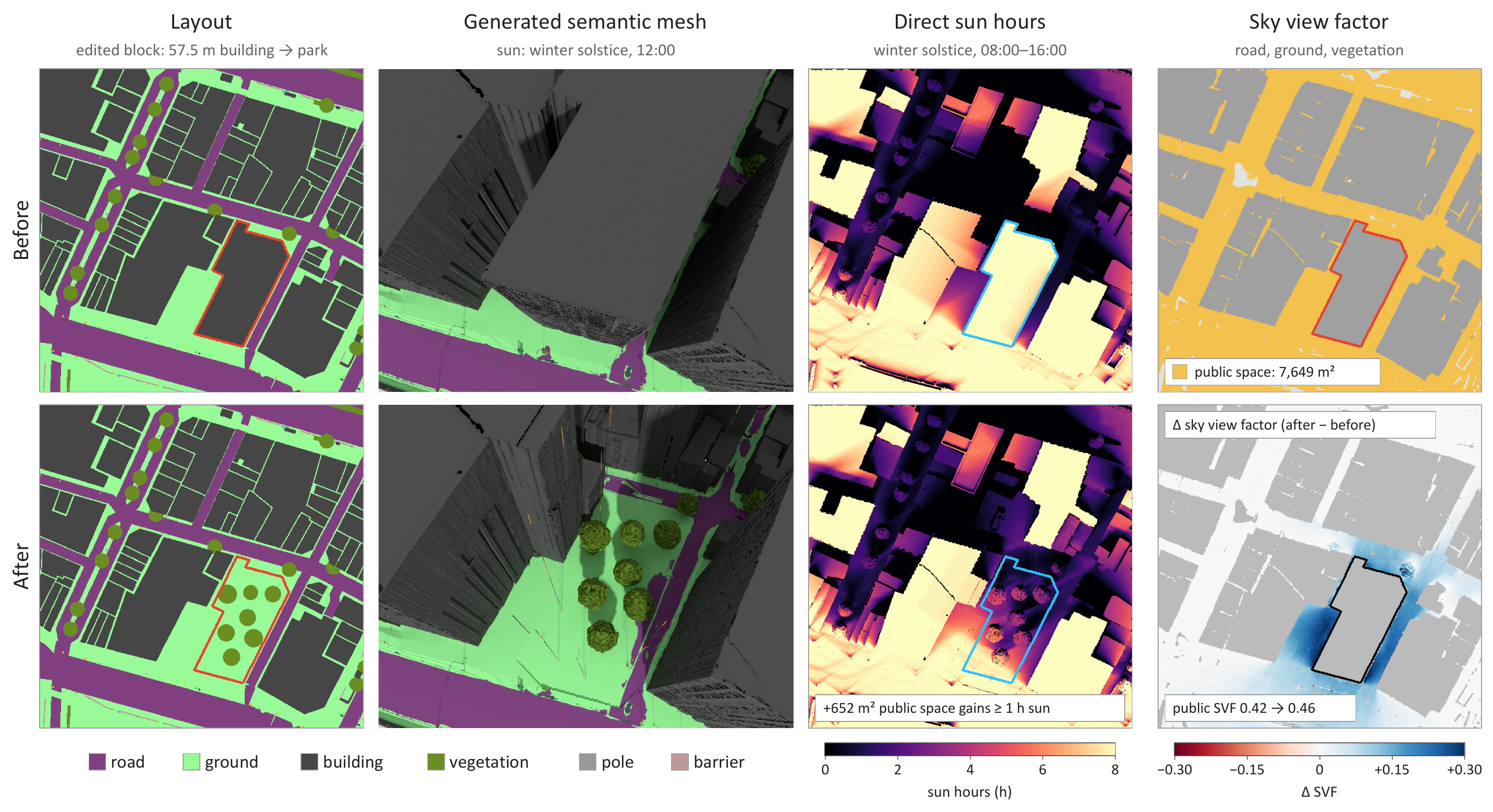}\vspace{-5pt}
  \caption{\textbf{Urban analysis on generated semantic meshes.} We replace a $57.5$\,m-tall building block (red outline) with a park in the layout of a Tokyo scene from the out-domain split and compare the generated scenes before and after the edit. We visualize direct sun hours on the winter solstice and changes in the sky view factor over public spaces (road, ground, and vegetation).}
  \label{fig:suppl_urban_analysis}\vspace{-10pt}
\end{figure*}
Since \ours{} generates explicit meshes with semantics, the generated scenes can be directly used for urban environmental analysis.
In \cref{fig:suppl_urban_analysis}, we demonstrate this capability by generating two urban scenes before and after a layout edit that replaces a building block of approximately $1{,}000$\,m$^2$ with a park containing ground and trees.
Using ray casting on the generated meshes, we evaluate direct sun hours and sky view factors over public spaces identified by their semantic labels.
After the edit, $652$\,m$^2$ of surrounding public space gains at least one hour of direct sunlight, while the mean sky view factor over all public space increases from $0.42$ to $0.46$.
The analysis accounts for the generated geometry of both buildings and vegetation, including shadows cast by the trees.
This demonstrates how our method enables the evaluation of different urban layouts without manually constructing 3D scenes, although the accuracy of such analyses depends on the fidelity of the generated geometry.

\section{Limitations and Future Work}
\label{sec:suppl-limitation}
Despite its ability to generate detailed urban meshes from layouts, \ours{} has several limitations.
First, thin structures such as poles, lamp arms, and traffic signs are sometimes missing or incompletely generated (e.g., appearing disconnected or floating), as their dimensions can fall below the voxel resolution of the sparse structure.
Second, rare semantic classes tend to be predicted less accurately than common classes such as buildings, roads, and vegetation, due to their limited frequency in the training data.
Third, generated buildings may exhibit architectural styles biased toward the cities represented in the training data.

Future work could explore higher-resolution geometry generation to better preserve fine structures.
Expanding the scale and diversity of urban mesh datasets could improve both rare-class prediction and architectural diversity.
In addition, developing more fine-grained conditioning mechanisms for each region could provide greater control over the generated urban scenes.
\end{document}